\documentclass{article} % For LaTeX2e
\usepackage{iclr2027_conference,times}

\usepackage{amsmath,amsfonts,bm}

\def\eqref#1{equation~\ref{#1}}
\def\1{\bm{1}}

\DeclareMathAlphabet{\mathsfit}{\encodingdefault}{\sfdefault}{m}{sl}
\SetMathAlphabet{\mathsfit}{bold}{\encodingdefault}{\sfdefault}{bx}{n}

\DeclareMathOperator*{\argmax}{arg\,max}

\usepackage{hyperref}
\usepackage{url}

\newcommand{\OurMethod}{{CCDIP}\xspace}
\usepackage{graphicx}  % for \includegraphics
\usepackage{caption}   % optional, for better caption formatting
\usepackage{subcaption}   % optional, for better caption formatting
\usepackage{wrapfig}
\usepackage{tikz}      % subfigure letters overlaid on images

\usepackage{paralist}  % for inparaenum
\usepackage{booktabs}  % professional-quality tables

\usepackage{xspace}  % command to intelligently insert a trailing space after custom text macros

\usepackage{comment}

\usepackage{algorithm}
\usepackage{algorithmic}

\usepackage{bbm}
\usepackage{dsfont}
\usepackage{amssymb}
\usepackage{amsmath}

\renewcommand{\S}{\mathcal{S}}
\newcommand{\A}{\mathcal{A}}

\newcommand{\one}{\mathds{1}}

\newcommand{\subtask}{\tau}
\newcommand{\Subtask}{\mathcal{T}}

\newcommand{\ctx}{\theta}          
\newcommand{\Ctx}{\Theta}           

\usepackage{amsthm}
\theoremstyle{plain}

\theoremstyle{remark}

\newif\ifdraft
\drafttrue % enable comments

\ifdraft
  \newcommand{\TODO}[1]{\textcolor{red}{[TO DO: #1]}}
  \newcommand{\sounak}[1]{\textcolor{magenta}{[SB: #1]}}
  \newcommand{\mkh}[1]{\textcolor{purple}{[MKH: #1]}}
  \newcommand{\guy}[1]{\textcolor{blue}{[guy: #1]}}
  \newcommand{\deepak}[1]{\textcolor{green}{[deepak: #1]}}
  \newcommand{\bonnie}[1]{\textcolor{cyan}{[BY: #1]}}
  \newcommand{\eugene}[1]{\textcolor{orange}{[EV: #1]}}
  \newcommand{\emily}[1]{\textcolor{violet}{[ES: #1]}}
\else
  \newcommand{\TODO}[1]{}
  \newcommand{\sounak}[1]{}
  \newcommand{\mkh}[1]{}
  \newcommand{\guy}[1]{}
  \newcommand{\deepak}[1]{}
  \newcommand{\bonnie}[1]{}
  \newcommand{\eugene}[1]{}
  \newcommand{\emily}[1]{}
\fi

\title{Inferring cognitive profiles with \\ cognition-conditioned deep inverse planning}

\author{Sounak Banerjee$^{1}$, Deepak Edakkattil Gopinath$^{2}$, Bonnie Yang$^{1}$, Emily Sumner$^{2}$, \\
\textbf{Guy Rosman$^{2}$, Eugene Vinitsky$^{3}$ \& Mark K.~Ho$^{1}$ }\\
$^{1}$Department of Psychology, New York University, New York, NY 10003, USA \\
$^{2}$Toyota Research Institute, Cambridge, MA 02139, USA \\
$^{3}$Tandon School of Engineering, New York University, Brooklyn, NY 11201, USA \\
\texttt{\{sounak.banerjee,by2370,eugenevinitsky,mark.ho\}@nyu.edu} \\
\texttt{\{deepak.gopinath,emily.sumner,guy.rosman\}@tri.global}
}

\iclrfinalcopy % Uncomment for camera-ready version, but NOT for submission.
\begin{document}

\maketitle

\begin{abstract}
   Bounded rationality proposes that humans think and act as best they can given limited cognitive resources. 
   For example, to solve complex problems, people routinely engage in \emph{subtasking}, in which they chain together solutions to simpler subtasks.
   But the boundedly rational solution to a task depends on a person's \emph{cognitive profile}, the individual factors that determine what they find rewarding or cognitively effortful.
   This makes it hard to use bounded rationality to analyze human behavior in naturalistic tasks, as it requires computing optimal solutions under many different candidate profiles.
   Our method, \emph{cognition-conditioned deep inverse planning} (\OurMethod), addresses this by training a single hierarchical policy that takes cognitive parameters as input and yields tractable action likelihoods.
   By inverting this forward model, we can then recover people's subtasking strategies and cognitive profiles from their behavior.
   In simulation, \OurMethod recovers parameters of agents with known profiles. 
   On a new dataset of participants performing a driving task ($N = 39$, ${\sim}240{,}000$ timesteps), \OurMethod shows that attentional factors are needed to explain behavior and reveals stable individual differences in cognitive parameters.
   \OurMethod thus offers a route to theory-driven, interpretable cognitive modeling in naturalistic tasks where traditional approaches do not scale.
\end{abstract}

\section{Introduction}

Humans systematically depart from \emph{idealized rationality}~\citep{tversky1974Judgment}, but many of these departures are rational once cognitive costs are taken into account, a principle known as \emph{bounded rationality}~\citep{simon1955behavioral,lieder2020Resourcerational}.
Turning this principle into models that can be fit to behavior, however, remains difficult, especially in complex, naturalistic tasks.

The first difficulty is that bounded-rational solutions depend on a person's \emph{cognitive profile}, the unobservable psychological factors that make certain mental operations easier or harder for someone to perform.
For instance, working memory capacity varies across people, and people with less available capacity rely on it less~\citep{collins2012much}.
Second, bounded rationality says that people make \emph{meta-cognitive choices} (e.g., choosing what to remember or attend to) that only manifest in observable behaviors indirectly~\citep{gershman2015computational,lieder2017Strategy}.
Finally, in all but the simplest of tasks, a person's unobservable cognitive state evolves over time; for example, when driving, a person might initially attend to a car in front of them, but ignore it after passing it.
In short, using bounded rationality to model decisions requires dealing with at least three sources of uncertainty: \textit{individual cognitive profiles}, \textit{meta-cognitive choices}, and \textit{cognitive dynamics}.

\begin{figure}
    \centering
    \begin{subfigure}[t]{0.5\linewidth}
        \centering
        \phantomcaption\label{fig:main-decision-maker}%
        \begin{tikzpicture}
            \node[inner sep=0] (img) {\includegraphics[width=\linewidth]{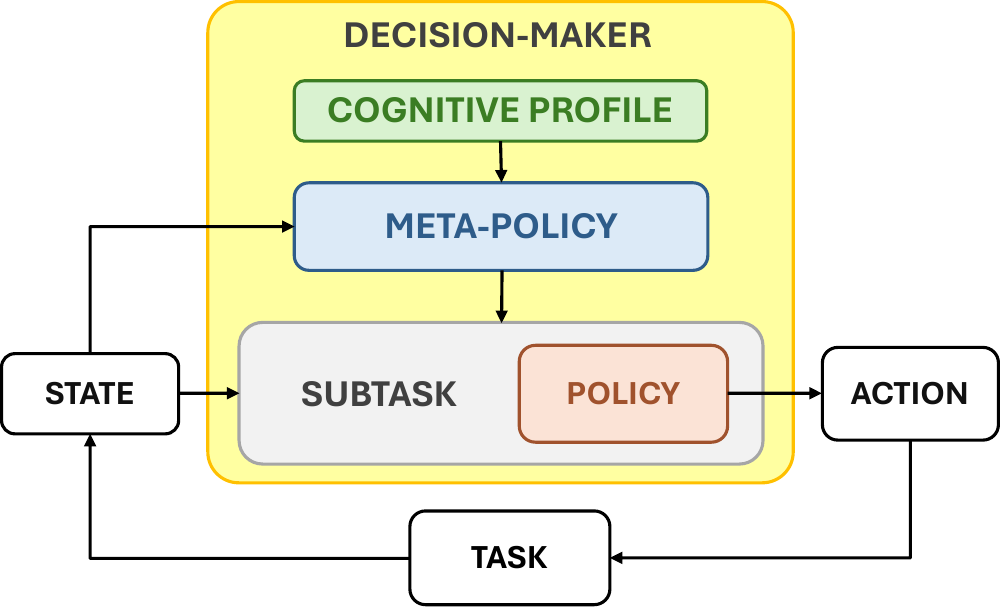}};
            \node[overlay, anchor=north west, inner sep=1pt] at ([xshift=4pt]img.north west) {\textbf{(\thesubfigure)}};
        \end{tikzpicture}
    \end{subfigure}
    \hspace{.5cm}
    \begin{subfigure}[t]{0.2\linewidth}
        \centering
        \phantomcaption\label{fig:main-human}%
        \begin{tikzpicture}
            \node[inner sep=0] (img) {\includegraphics[width=\linewidth, height=1.665\linewidth, keepaspectratio=false]{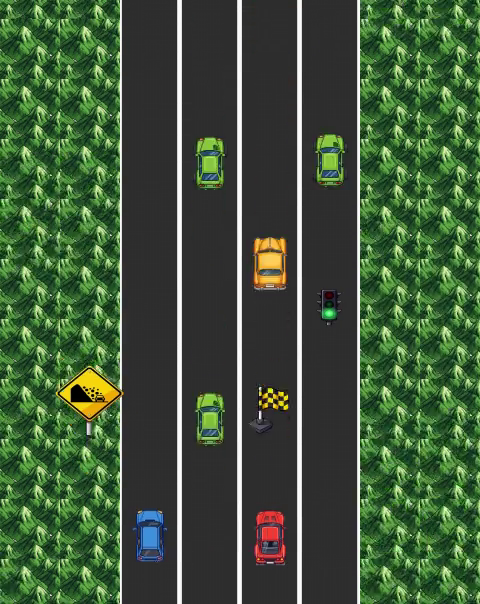}};
            \node[overlay, anchor=north east, inner sep=1pt] at ([xshift=-1pt]img.north west) {\textbf{(\thesubfigure)}};
        \end{tikzpicture}
    \end{subfigure}%
    \hspace{.5cm}
    \begin{subfigure}[t]{0.2\linewidth}
        \centering
        \phantomcaption\label{fig:main-RL}%
        \begin{tikzpicture}
            \node[inner sep=0] (img) {\includegraphics[width=\linewidth]{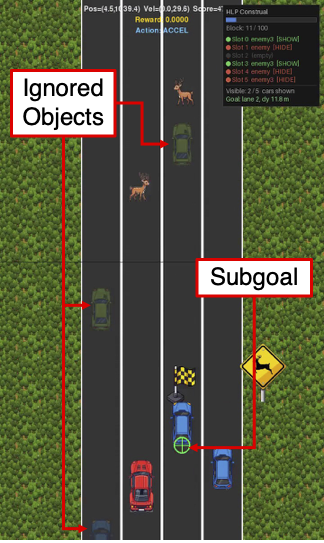}};
            \node[overlay, anchor=north east, inner sep=1pt] at ([xshift=-1pt]img.north west) {\textbf{(\thesubfigure)}};
        \end{tikzpicture}
    \end{subfigure}
    \caption{(a) Schema of boundedly rational subtasking. People have limited memory, attention, and time, so they solve long-horizon tasks by sequencing \emph{policies} (orange box) that solve \emph{subtasks} (gray box). A subtask is a temporary simplification of the task that determines factors such as the current goal (e.g., which nearby location to reach) or state representation (e.g., what objects can be ignored). Subtask selection and updating is guided by a \emph{meta-policy} (blue box) that chooses subtasks based on the decision-maker's \emph{cognitive profile} (green box), the psychological factors that determine what is cognitively effortful or rewarding. (b) Driving task used to study human subtasking. Participants control the red car and were told to reach the end of the road as quickly as possible while collecting flags and avoiding other objects (see Section~\ref{sec:task-desc}). (c) Visualization of a subtasking agent trained via hierarchical deep RL that forms subtasks by selecting a subgoal ($\textcolor{green!60!black}{\boldsymbol{\oplus}}$ symbol) and ignoring objects (translucent cars; see Section~\ref{sec:model-implementation}). 
}
\label{fig:main}
\end{figure}

We propose \emph{cognition-conditioned deep inverse planning} (\OurMethod), a method that amortizes the overhead of computing bounded-rational solutions under different cognitive profiles and also provides a likelihood for action trajectories that can be straightforwardly evaluated. 
Our key idea is to train a single hierarchical policy on a version of a base task (e.g., a driving simulator) augmented with random cognitive profiles (e.g., combinations of attentional costs, heuristic dispositions, and outcome preferences), and then invert this policy for inference.
We apply \OurMethod to \emph{subtasking} (Figure~\ref{fig:main}), the sequencing of goals and attention over time, in simulated agents with known cognitive profiles and show that these parameters can be accurately recovered.
Finally, we apply this method to human data collected on a driving task ($N = 39$ participants) to make inferences about their subtasking strategies and cognitive profiles. 
These results suggest that \OurMethod offers a promising framework for scaling up interpretable cognitive modeling to complex domains.

\section{Background}

%############################################ 1 ############################################## 

% Bounded rationality
Bounded rationality recasts apparent sub-optimalities in human behavior as optimal decisions given realistic cognitive limitations~\citep{gershman2015computational}. 
From this perspective, habits~\citep{daw2005Uncertaintybased}, myopic planning~\citep{vanopheusden2023Expertise}, and simplified task representations~\citep{ho2023Rational} are cognitive strategies that enable people to make good decisions while minimizing mental effort. 
One such strategy, and the focus of this paper, is \emph{subtasking}, the process of repeatedly adopting a local subgoal and scoping planning to a simplified model of the environment.
The structuring of goal-directed behavior into sequences of subtasks is a classic topic in psychology~\citep{miller1960Plans,newell1972Human} and neuroscience~\citep{botvinick2008Hierarchical,BOTVINICK2009Hierarchically,solway2014Optimal}, and recent work shows that people form individual subgoals and simplifications according to bounded rational principles by trading off their utility and the cost of the representation~\citep{Ho2022People,correa2023Humans}.
Intelligently sequencing subtasks therefore involves making a series of \emph{meta-cognitive decisions}, tacit choices about what to attend to and what to aim for that may be better or worse at producing effective actions in a task.
Unsurprisingly, modeling the latent choice dynamics underlying processes like subtasking remains challenging; existing methods apply to small, discrete tasks where candidates can be enumerated or focus on selecting a single subtask for a problem~\citep{Ho2022People,ho2023Rational,Banerjee2025Estimating}.

More broadly, inferring cognitive variables such as goals, rewards, and beliefs is the focus of inverse RL~\citep{abbeel2004Apprenticeship,ziebart2008Maximum} and inverse planning~\citep{Baker2009Action}, in which a model of rational action is inverted to infer cognitive states. 
These approaches have been used to model humans in interactive settings, where a system can use a model of a person's intentions to guide its actions~\citep{dragan2013Legibility,russell2019human}.
More recent work extends inference beyond rewards to other variables, such as false beliefs and inconsistency~\citep{evans2016Learning}, biases~\citep{shah2019Feasibility}, bounded search~\citep{zhi-xuan2020Online}, and attentional heuristics~\citep{Banerjee2025Estimating}. 
These methods share the limitations identified above, namely, that because inference requires repeatedly solving planning problems, they are either confined to small discrete domains or to inference about a single meta-cognitive choice.

\OurMethod aims to overcome these limitations by drawing on two ideas from RL.
First, we use hierarchical RL~\citep{sutton1999MDPs,dietterich2000Hierarchical} to formalize subtask selection under a cognitive profile as a sequential decision-making problem with a well-defined optimal solution.
Second, as in techniques like goal-conditioned RL~\citep{schaul2015Universal} and contextual MDPs~\citep{hallak2015Contextual}, we can recast finding optimal policies for multiple related problems as finding the optimal policy for a single parameterized problem. 
This allows us to have a single network trained across a distribution of cognitive profiles stand in for a family of bounded rational subtasking strategies.
The trained network serves as a forward model of subtasking, which we then invert to perform inference about people's cognitive profiles from their behavior on a task.

% !TEX root = ../iclr2027_conference.tex

\section{Cognition-Conditioned Deep Inverse Planning}
This section presents Cognition-Conditioned Deep Inverse Planning (\OurMethod), our method for inferring the cognitive profile parameters of boundedly rational agents.
We will review preliminaries from reinforcement learning~\citep{sutton1998Reinforcement}, formalize subtasking under different cognitive profiles given a base task, and then turn to how the optimal solution to a cognition-conditioned task can be used to perform inference from behavioral data.
Throughout, we write $\Delta(X)$ for the probability simplex over a set $X$ and $\one[\cdot]$ for the indicator function.

\subsection{Preliminaries}

\paragraph{Markov Decision Processes.} 
We model a task (e.g., a driving simulator) as a \emph{Markov Decision Process} (MDP), a tuple $\langle \S, \A, T, R, \gamma \rangle$, with state space $\S$, action space $\A$, transition function $T : \S \times \A \rightarrow \Delta(\S)$, reward function $R: \S \times \A \rightarrow \mathbb{R}$, and discount rate $\gamma \in [0, 1]$.
A \emph{contextual MDP} (CMDP) is a family of MDPs $\{\mathcal{M}_\theta \}$ indexed by a context $\theta \in \mathbb{R}^n$~\citep{hallak2015Contextual}.
We use $\theta$ to designate a decision-maker's cognitive profile. This includes outcome preferences (e.g., the perceived penalty for crashing), via a reward function $R_\theta$.
The rest of the task MDP ($\S, \A, T, \gamma$) are assumed fixed for all $\mathcal{M}_\theta$, but in Section~\ref{sec:cog-conditioned-subtasking}, we elaborate on how $\theta$ parameterizes other factors in a cognitive profile.
The optimal value function of $\mathcal{M}_\theta$ for each $s \in \S$ is $V^*_\theta(s) = \max_a \{R_\theta(s, a) + \gamma \sum_{s'}T(s' \mid s, a)V^*_\theta(s')\}$, the optimal state-action value function for each $s, a \in \S \times \A$ is $Q^*_\theta(s, a) = R_\theta(s, a) + \gamma \sum_{s'}T(s' \mid s, a)V^*_\theta(s')$, and the randomized optimal policy is $\pi^*_\theta(a \mid s) \propto \one[Q^*_\theta(s, a) = V^*(s)]$. 

\paragraph{Factored states with masked variables.}
We assume a factored, maskable representation of the state space, which allows us to capture human selective attention to task variables~\citep{Ho2022People,Banerjee2025Estimating}. 
Given a finite set of \emph{variable names}, $\mathsf{Vars}$, and set of values, $\mathsf{Vals}^{\bot}$, that includes a designated \emph{masking value} $\bot$, the state space is all assignments of variables to values $\S = \mathsf{Vars} \to \mathsf{Vals}^{\bot}$. 
Variables name object properties: a scene with two cars has states over $\mathsf{Vars} = \{\mathtt{car\_1.position}, \mathtt{car\_1.speed}, \mathtt{car\_2.position}, \mathtt{car\_2.speed}\}$. 
Given a state $s$ and variable $\texttt{v}$, we write $s_\texttt{v}$ to denote the value assigned to $\texttt{v}$ in $s$. 
Additionally, given a set of variables $c \subseteq \mathsf{Vars}$ and state $s$, we write $s[c]$ to denote the state with all variables \emph{not} in $c$ set to the masked value $\bot$. 
That is, $s[c] = \{\texttt{v} \mapsto s_\texttt{v} \mid \texttt{v} \in c\} \cup \{ \texttt{v} \mapsto \bot \mid \texttt{v} \in \mathsf{Vars} \setminus c\}$.

\subsection{Cognition-conditioned subtasking}
\label{sec:cog-conditioned-subtasking}

\paragraph{Subtasks.} Bounded rationality proposes that when faced with complex, seemingly intractable tasks, humans adopt cognitive strategies to most effectively utilize their limited cognitive resources~\citep{simon1957models}. 
One such strategy is to construct and solve simplified, tractable \emph{subtasks} that, when appropriately sequenced, can achieve good performance on the full task~\citep{botvinick2008Hierarchical}. 
For instance, when driving, one might adopt a local positional goal, such as to switch to a lane ahead of another car, and scope attention to goal-relevant variables, such as the other car's location and speed, while ignoring irrelevant variables, such as its color. 
Goals and attentional scope evolve over time: once the goal position is reached or passed, one selects a new goal and scope.

Inspired by work in hierarchical RL~\citep{dietterich2000Hierarchical}, we formalize a subtask on a task $\mathcal{M}_\theta$ as a tuple $\tau = \langle R_\tau, \beta_\tau, c_\tau \rangle$, where the \emph{goal} of a subtask is represented by the \emph{pseudo-reward function} $R_\tau: \S \times \A \to \mathbb{R}$ and \emph{termination function} $\beta_\tau: \S \to [0, 1]$, and the \emph{scope} of a subtask is represented by $c_\tau \subseteq \mathsf{Vars}$, a subset of task variables. 
The optimal subtask value from state $s \in \S$ is:
\begin{equation}
    V^*_{\tau}(s) = \max_a \bigg\{ R_\tau(s[c_\tau], a) + \Big(1 -\beta_\tau(s[c_\tau])\Big) \, \mathbb{E}_{T}\Big[V^*_{\tau}(s')\Big] \bigg\},
\end{equation}
with a corresponding optimal subtask policy $\pi^*_\tau(a \mid s)$. 
Note that the optimal subtask policy is only directly optimizing subtask pseudo-rewards $R_\tau$ over a chosen scope $c_\tau$, and not the ground task rewards, $R_\theta$; although the pseudo-rewards can be designed to reflect the full task rewards.

\paragraph{Cognition-conditioned semi-MDPs.} 
How should a cognitively limited agent select and sequence subtasks? 
Our central argument is that the right strategy depends on one's cognitive profile, the internal factors that define one's cognitive environment.
Here, motivated by work on task simplification in human planning~\citep{Ho2022People}, we focus on cognitive profiles defined by a person's attentional costs and biases (e.g., the mental effort required to attend to multiple objects), goal-selection biases (e.g., how far ahead to set a local goal), and outcome preferences (e.g., the perceived cost of hitting another car).
This combination of factors allows us to go beyond simple forms of inverse RL~\citep{abbeel2004Apprenticeship} that do not incorporate bounded rationality and consider sub-optimal behavior resulting from the interaction of preferences, selective attention, and planning.

Formally, we construct a \emph{cognition-conditioned semi-MDP} from a task MDP $\mathcal{M}_\theta$ and subtask set $\mathcal{T}$ by treating subtasks as temporally extended actions and using the construction in \cite{sutton1999MDPs}. 
The resulting semi-MDP has states $\S$, actions $\mathcal{T}$, and semi-Markov transition and reward functions indexed by a cognitive profile $\theta$. 
Selecting a subtask $\tau \in \mathcal{T}$ from $s$ executes its optimal policy $\pi^*_\tau$ until the subtask terminates, producing a \emph{sub-episode} $(s_0, a_0, \ldots, s_k)$ of random length $k$ with $s_0 = s$.
The semi-MDP transition function $P(s', k \mid s, \tau)$ is the distribution over terminal states and durations induced by $\pi^*_\tau$, $T$, and $\beta_\tau$.
The semi-MDP reward is the ground reward accumulated over the sub-episode, reweighted by outcome preferences and penalized by cognitive costs:
\begin{equation}
    \label{eqn:reward-subtask}
    \bar{R}_\theta(s, \tau) = \mathbb{E}_{\pi^*_\tau, T} \left[ 
        \sum_{t=0}^{k-1}  
        \gamma^t R_\theta(s_t, a_t)
        \middle| s_0 = s
    \right]
    - C_\theta(s, \tau)
\end{equation}
where $R_\theta$ is the parameterized task reward, and $C_\theta$ is the parameterized cognitive cost: an attentional cost that grows with the size of the scope $|c|$ and expected duration of the subtask, and a goal-selection bias that penalizes goals by proximity. 
The optimal value from a state $s \in \S$ is then:
\begin{equation}
    \bar{V}^*_\theta(s) = \max_{\tau} \left\{ 
        \bar{R}_\theta(s, \tau) + 
        \sum_{s', k} P(s', k \mid s, \tau) \gamma^k \bar{V}^*_\theta(s') 
    \right\},
    \label{eq:smdp-value}
\end{equation}
with corresponding optimal state-action subtasking value $\bar{Q}^*_\theta(s, \tau)$.

\paragraph{Subtasking policies}
We consider subtasking strategies that depend on two factors: the optimal value under the cognition-conditioned semi-MDP, which captures people's capacity for boundedly rational subtasking; and the effect of attentional heuristics on subtasks, for instance, the tendency to heuristically focus on cars that are moving quickly. 
Thus, an \emph{attention-biased subtasking policy} is:
\begin{equation}
    \label{eqn:biased-selection-policy}
    \mu_{\theta} (\tau \mid s) \propto 
        \exp \left \{\bar{Q}^*_\theta(s, \tau) + H_\theta(s, \tau) \right \},
\end{equation}
where heuristic strategies are represented with a linear \emph{bias function} $H_\theta(s, \tau) = \sum_i \theta_{H, i} \, \phi_i(s, \tau)$, with each $\phi_i: \S \times \mathcal{T} \to \mathbb{R}$ a real-valued feature of the state and $\theta_{H, i}$ the $i$th heuristic bias weight.

\subsection{Inferring cognitive profiles from behavior}
Throughout, we have used $\theta$ to denote cognitive profile parameters related to a person's outcome preferences (via $R_\theta$), cognitive costs (via $C_\theta$), and attentional heuristics (via $H_\theta$).
This highlights the various non-obvious ways in which an individual's cognitive profile can affect the task they are performing as well as the generality of our approach. 
Moreover, given our formulation of an attention-biased subtasking policy $\mu_\theta$ and subtask policy $\pi^*_\tau$, we can now state a likelihood for a cognitive profile given a state-action trajectory $\zeta = \langle s_1, a_1, ..., s_N, a_N \rangle$ as:
\begin{equation}
    \label{eqn:likelihood-func}
    \mathcal{L}(\theta; \zeta) = \sum_{\tau_{1:N}} \prod_{t = 1}^{N} p_\theta(\tau_t \mid \tau_{t-1}, s_t) \pi^{*}_{\tau_t}(a_t \mid s_t)
\end{equation}
where the subtask transition kernel is $p_\theta(\tau' \mid \tau, s') = (1 - \beta_\tau(s'))\one[\tau = \tau'] + \beta_{\tau}(s')\mu_\theta(\tau' \mid s')$ and $\tau_0$ is a fixed null subtask.
The inverse problem of estimating cognitive profile parameters from behavioral data $\zeta$ can then be expressed in terms of maximum-likelihood estimation:
\begin{equation}
    \label{eqn:mle-theta}
    \theta^* = \argmax_{\theta} \mathcal{L}(\theta; \zeta)
\end{equation}
In practice, we solve Equation~\ref{eqn:mle-theta} by pretraining a network that provides the single optimal state-action subtasking value function $\bar{Q}_\theta^*$ over a distribution of cognitive profiles $\theta$ (up to a state-dependent constant) and single optimal subtask policy $\pi^*_\tau$ over a distribution of subtasks $\tau$.
This effectively amortizes the cost of the most expensive step of inference: computing optimal action-level and subtask-level plans under candidate cognitive profiles.

\begin{figure}
    \centering
    % \begin{subfigure}[t]{0.57\linewidth}
    %     \centering
    %     \includegraphics[width=\linewidth]{figures/ArchitectureAbstract2.png}
    %     \caption{}
    %     \label{fig:architecture-abstract}
    % \end{subfigure}%
    \begin{subfigure}[t]{0.55\linewidth}
        \centering
        \phantomcaption\label{fig:architecture-abstract}%
        \begin{tikzpicture}
            \node[inner sep=0] (img) {\includegraphics[width=\linewidth]{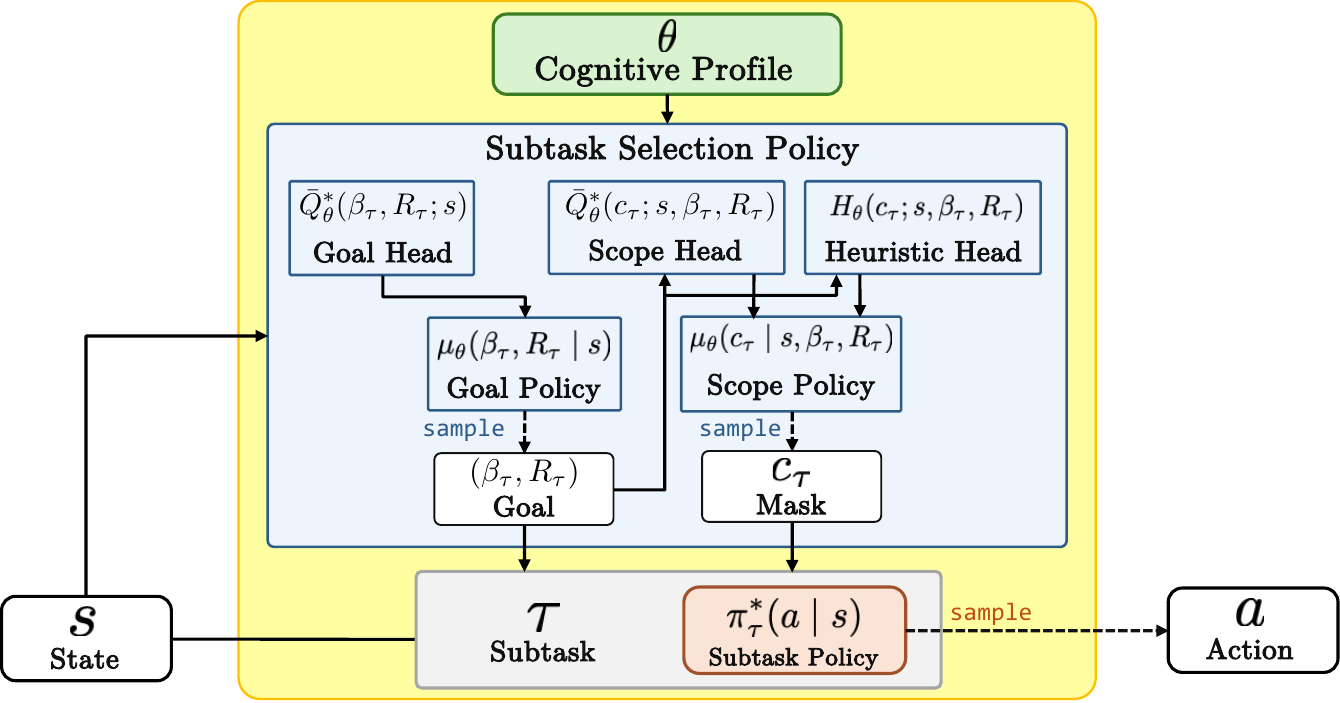}};
            \node[anchor=north west, inner sep=1pt] at (img.north west) {\textbf{(\thesubfigure)}};
        \end{tikzpicture}
    \end{subfigure}%
    % \hfill
    \hspace{1em}
    \begin{subfigure}[t]{0.40\linewidth}
        \centering
        \phantomcaption\label{fig:att-cost-param}%
        \begin{tikzpicture}
            \node[inner sep=0] (img) {\includegraphics[width=\linewidth]{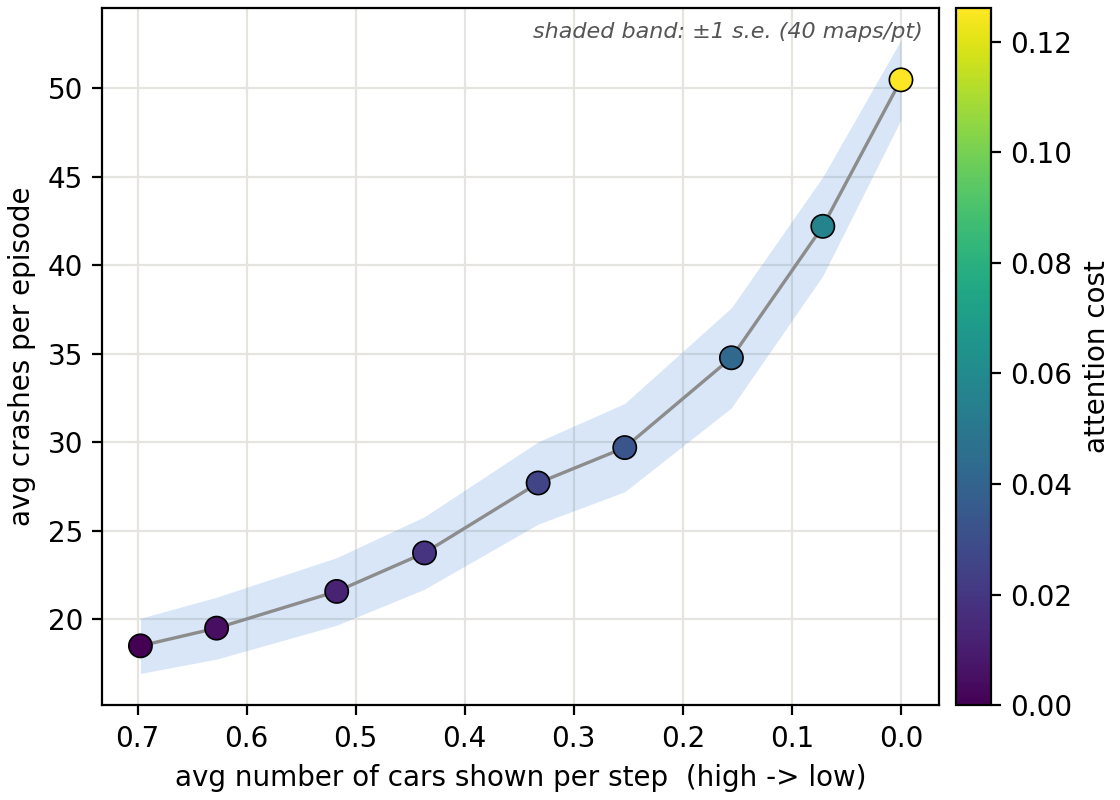}};
            \node[overlay, anchor=north west, inner sep=1pt] at ([xshift=-10pt]img.north west) {\textbf{(\thesubfigure)}};
        \end{tikzpicture}
    \end{subfigure}
    \caption{
    (a) Deep hierarchical subtasking policy architecture. A subtask $\tau = \langle R_\tau, \beta_\tau, c_\tau \rangle$ consists of a reward function, termination function, and scope (i.e., object mask). We first train a \emph{subtask policy} $\pi^*_\tau$ (orange box) to select low-level actions conditioned on a subtask $\tau$. We then have a \emph{subtask selection policy} $\mu_\theta$ (blue box) select subtasks conditioned on cognitive profile parameters $\theta$ (green box). Subtasks are selected by sampling a reward and termination function (i.e., a goal) and then a scope. The subtask policy is then run until termination, following~\cite{sutton1999MDPs}. Optimal profile-conditioned subtask selection values $\bar{Q}_\theta$ are obtained by training on the full task. Heuristic values $H_\theta$ are a linear combination of hand-selected features. Both $\pi_\tau$ and $\mu_\theta$ are trained with PPO~\citep{schulman2017PPO}; see Appendix~\ref{ref:policy-architecture} for full details.
    (b) Simulating cost-performance tradeoffs. Higher attentional cost leads to subtasks that ignore more cars, which increases crashing. Bands represent standard errors aggregated over 40 simulated episodes.
    % The leftmost point corresponds to an agent that attends to the full scene ($C_\ctx=0$), and serves as a baseline collision rate.
    }
    \label{fig:architecture-and-cog-effects}
\end{figure}

\section{Experiments}

To validate our approach, we first measured its accuracy in recovering known cognitive profiles from synthetic data on a 2D driving task. We then used human performance data on the same task to perform an ablation study with our model, and found that attentional factors account for a substantial proportion of human behavior.

\subsection{Task}\label{sec:task-desc}

% \begin{figure}
%     \centering
%     \includegraphics[width=0.3\linewidth]{figures/PsychDrive_screenshot.png}
%     \caption{A screenshot of the driving simulator. The red car is the \emph{ego} car (human/agent controlled). The road sign and the traffic light in the scene are distractors. The flag in front is a collectible.}
%     \label{fig:screenshot}
% \end{figure}

To study behavior in a complex continuous task, we developed a 2D driving simulator (Figures~\ref{fig:main}b and~\ref{fig:main}c). The task involves driving a car (henceforth referred to as the \emph{ego} car) down a road as fast as possible without crashing into other objects, while collecting flags randomly placed along the road.

\paragraph{Task rewards.} 
Task performance was scored using point penalties, each reflecting a different aspect of real-world driving: a 1 point \emph{time penalty} every 2 seconds, to encourage driving faster; a 10 points \emph{collision penalty} per crash; and a 1 point \emph{missed-flag penalty} each time the agent passes a flag without collecting it. Participants began each episode with 500 points and were instructed to retain as many points as possible, which required trading off between penalties (e.g., driving faster saves time but increases collision probability).

\paragraph{Action space.} 
The task allows five base actions (accelerate, left, right, brake, no-operation) and four composite actions (accelerate-left, accelerate-right, brake-left, brake-right). Left and right actions snap the car to the center of the adjacent lane. For the human task, the actions map to WASD or IJKL key combinations for left-handed and right-handed participants, respectively: W/I accelerates, A/J slides left, D/L slides right, and S/K brakes. Composite actions are executed as key combinations (e.g., W+A for accelerate-left). For the RL task, all nine actions are mapped to a 1D discrete action space. The ego vehicle also always moves at a minimum speed, which prevents participants from stalling and probes attentional capacity by forcing decisions under time pressure.

The simulator is a NumPy~\citep{harris2020array} based Python script, enabling fast simulation and integration with standard RL libraries including 
% PyTorch %\cite{paszke2019pytorch}
%, 
OpenAI Gymnasium %\cite{brockman2016openai}
and PufferLib \citep{Suarez2024pufferlib}. For human participants, the script runs in the browser using Pyodide \citep{pyodide_2021}, invoked using HTML and JavaScript; for RL policies, it is instantiated using a Gymnasium interface.

\subsection{Model Implementation}
\label{sec:model-implementation}

A parameterized hierarchical deep reinforcement learning policy was trained on the task to model human behavior. Its structure implements the \OurMethod approach: the top level is the subtask selection policy $\mu_\ctx (\subtask \mid s)$, which chooses a subtask $\subtask$ for the low-level subtask policy $\pi^*_{\subtask}$ to execute (Figure~\ref{fig:architecture-abstract}).

\paragraph{Subtask policy.}

We trained the generalist subtask policy $\pi^*$ on subtasks defined by randomly sampling goal positions along the map, using full (unmasked) observations spanning all object configurations; construed policies are obtained by masking input states. Masked objects are encoded with the same padding values as absent objects, so construed states fall within the domain of the training distribution of the generalist policy. The goal-conditioned objective included a bonus for reaching the goal, a penalty for passing it unreached, a constant per-step cost encouraging faster goal-reaching, and a collision penalty balanced against the goal-reaching bonus. The collision penalty was carefully chosen to produce a ``cautiously obedient'' policy: it avoids preventable crashes but prioritizes goal reaching if the goal position overlaps with another object, transferring the responsibility of selecting good goals to the subtask selection policy. Because the agent always moves at a minimum forward speed (see ``Action space''), every sub-episode is guaranteed to terminate by either reaching or passing the goal in a finite number of timesteps.

\paragraph{Subtask selection policy.}

We trained the subtask selection policy on the cognition-conditioned semi-MDP. We define the training context $\ctx_{train} = [\ctx_R, \ctx_C]$. Concretely, $\ctx_C$ contains the multiplier for attentional cost and the goal proximity cost (subtask planning horizon), while $\ctx_R$ weighs two behavioral parameters: collision cost (preference for risky behavior) and goal-flag distance cost (priority for flag collection). Each training step is a subtask decision whose reward is the sum of per-timestep returns (task reward $R_\ctx$ minus cognitive cost $C_\ctx$) over the resulting sub-episode, which is effectively $\bar{R}_\ctx(s, \tau)$ (from Equation~\ref{eqn:reward-subtask}). Subtask-level returns were discounted at $\gamma = 0.5$. The active context $\ctx_{train}$ was supplied through the observation vector, so a single network learned effective subtask selection across the entire range $\Ctx_{train} \subseteq \mathbb R^4$. Training yielded the unbiased policy $\mu_\ctx$ (Equation~\ref{eqn:biased-selection-policy}, with $\ctx_H = 0$); heuristic biases were applied at inference.

\paragraph{Training details.}

The subtask policy is a multi-layer perceptron (MLP), while the subtask selection policy is a combination of an MLP and a DeepSets network \citep{zaheer2018deepsets}. Both policies are actor-critic networks trained with PPO \citep{schulman2017PPO}. We modified CleanRL's \citep{huang2022cleanrl} implementation of the PPO algorithm, to accommodate the hierarchical and parameterized policy architecture. See the Appendix for further implementation details. Training was done using PufferLib's asynchronous vectorization environment \citep{suarez2025pufferlib}. The subtask policy was trained for 800 million environment steps and the subtask selection policy for 1.5 billion (${\sim}166$ million subtask decisions at ${\sim}9$ environment timesteps per subtask), requiring ${\sim}10$ and ${\sim}22$ hours respectively on an Ubuntu HPC node (NVIDIA L40S GPU, 50 CPU cores, and 64GB memory).

\subsection{Model Fitting}

Fitting the model to an observed trajectory requires evaluating $\mu_{\ctx}$ at each candidate $\ctx \in \Ctx$ at every recorded timestep, which by Equations~\ref{eqn:biased-selection-policy} and~\ref{eqn:likelihood-func} reduces to reading subtask probabilities from the trained selection network and reweighting them by the heuristic bias. We describe each step below.

\paragraph{Subtask probabilities.}

Given a task state ($s$) and context ($\ctx$), the subtask selection network outputs a logit vector $u \in \mathbb R^{28}$ over goal locations (4 lanes + 24 evenly-spaced forward distances, each bin mapping to a relative goal coordinate $(d_x, d_y)$) and a logit vector $v \in \mathbb R^6$ over masks for vehicles in the scene, giving $|\Subtask| = 4 \times 24 \times 2^6 = 6{,}144$ subtasks per decision. The mask size was chosen because fewer than 1\% of simulated steps had more than 6 vehicles in view; when more are present, the closest 6 are retained as candidates for masking and the rest are hidden. We define the unbiased probability of any subtask $\subtask \in \Subtask$, given state $s$ and context vector $\ctx$, as:

\begin{equation}
    \mu_\ctx ( \subtask \mid s )
    = p_{g,\subtask} \prod_{i=1}^6 p_{i}^{c_{\subtask,i}} (1-p_{i}) ^{1-c_{\subtask,i}},
\label{eq:factorized-policy}
\end{equation}

where $p_{g,\subtask} = \frac{e^{u_{g,\subtask}}}{\sum_{\subtask'}e^{u_{g,\subtask'}}}$, $p_i$ represents the logistic function $\sigma(v_i) = 1/(1+e^{-v_i})$, and $c_{\subtask,i} \in \{ 0, 1\}$ is the $i$\textsuperscript{th} element of the attention mask $c_{\subtask} \in \{ 0, 1 \}^6$.

\paragraph{Heuristic features.}

Given the selection probabilities above, the biased selection policy is obtained by reweighting with the bias function $H_\ctx$ (Equation~\ref{eqn:biased-selection-policy}). We use four heuristic features: 
\begin{inparaenum}[(1)]
    \item mean distance of the ego from all vehicles in the scope;
    \item distance of the ego from the closest vehicle in the scope;
    \item number of vehicles in the lanes between the ego and the goal, including ego and the goal lanes; and
    \item inverse time-to-collision (TTC), closing speed divided by the gap with the vehicle directly ahead, which is set to 0 when the scope contains no such vehicle.
\end{inparaenum}
The final model has eight free parameters--- four context and four bias parameters.

\paragraph{Likelihood estimation.} 
To estimate $\theta$ for an observed trajectory, we perform joint maximum likelihood estimation (Equation~\ref{eqn:mle-theta}) with gradient ascent, and exact gradients obtained by automatic differentiation in PyTorch using Adam \citep{kingma2017adam}.

\subsection{Experimental Data}
\label{sec:experimental-data}

\paragraph{Synthetic Data.} Synthetic data was generated by simulating our trained hierarchical policy in the task, using 100 unique $\ctx$-vectors randomly sampled from $\Ctx$. Each of the 100 policy profiles, $\mu_\ctx$, was simulated on the same 6 maps used for the human trials, generating data for 600 simulated episodes.

\paragraph{Human Data.} The simulator ran at a constant 30 frames per second (FPS). Data was recorded at a variable rate of ${\sim}14$ FPS: task state (positions, velocities, and properties of all objects in the scene) and participant actions were recorded every third frame (10 FPS), with additional frames stored at task events (flag collection or miss, collisions) to ensure all important events were captured. 

We collected data from 40 participants recruited through Prolific, a platform for recruiting human participants (www.prolific.com). Each participant completed 6 trials, each involving driving through a single map (which corresponds to a single RL episode). Map objects and their positions were generated from a random seed, per trial. The same 6 seeds were used for all participants, with the order of presentation counterbalanced across participants. All participants completed a consent form outlining the risks associated with the experiment. Participants received \$6 USD base compensation and up to \$2 USD as a performance bonus, computed relative to other participants in the batch. This research was reviewed and approved by New York University IRB. %(\emph{details of which IRB to be included after blind review}). 

Participant data were screened for task compliance prior to analysis. Trials scoring below 100 points---two standard deviations below the grand mean (M = 255.24, SD = 65.97)---were manually reviewed; those revealing extended inactivity were excluded. One participant scored below 100 on every trial and with video suggesting random key presses, so their data was excluded. In total, 10 out of 240 trials (6 trials $\times$ 40 participants; 4.17\%) were excluded.

\section{Results}

Before fitting our model to behavioral data, we confirmed that our policy did, in fact, adapt its behavior to different parameter values, through learned associations between context parameter values and context-dependent rewards. Figure~\ref{fig:att-cost-param}, for example, shows how our model behaves under different attentional costs. When the policy observes a high attentional cost $\ctx_C$, it selects subtasks with sparser attentional scopes, even when such scopes lead to more collisions. This demonstrates that the context parameters give direct, interpretable control over the policy's meta-cognitive tradeoffs, which justifies our use of $\mu_\ctx$ as a generative model of individual differences. To ensure the subtask selection model represents a wide range of behavior, we trained the agent to optimize on the following range of parameter values: [0,10] for collision cost, [0,0.15] for the attentional cost, [0,6] for goal proximity cost, and [0,1.5] for goal-flag distance cost.

\paragraph{Simulation Studies.} For the synthetic data, we measured the correlation between true ($\ctx$ used to generate the data) and the mean (over 6 maps) estimated parameter values. Among the context parameters, the goal-flag distance ($r = 0.75$, 95\% CI $[0.65, 0.83]$), and goal proximity cost ($r = 0.73$, $[0.64, 0.80]$) were recovered well, while attentional cost ($r = 0.58$, $[0.44, 0.70]$) and collision penalty ($r = 0.40$, $[0.22, 0.55]$) were recovered moderately. Recovery of the heuristic weights ($\ctx_H$) showed more variation, where the weight on the lead vehicle's inverse TTC was the best-recovered ($r = 0.85$, $[0.80, 0.89]$); mean vehicle distance ($r = 0.44$, $[0.25, 0.60]$) showed moderate recovery; and the weights for closest vehicle distance ($r = 0.25$, $[0.03, 0.45]$) and the number of vehicles in the goal path ($r = 0.23$, $[0.03, 0.41]$) recovered weakly. It should be noted that heuristics such as number of vehicles in the goal path and closest vehicle distance are critical for goal reaching with collision avoidance, and the policy network may have already learned these heuristics during training, leaving little variability for these parameters to explain, which could be a reason for their relatively low recoverability. 

To further show that attentional factors are necessary for explaining attention limited behavior, we compared the fit (log-likelihood) of our biased and attention limited model to a no-scopes model (a variant of the model with the heuristics and the attentional cost parameters frozen at 0), on the synthetic data. We found that accounting for attentional factors improved fit by $67.2$ points on average (95\% CI $[59.1, 75.8]$), across the 100 simulated driver profiles.

\begin{figure}[t]
    \centering
    \includegraphics[width=0.85\linewidth]{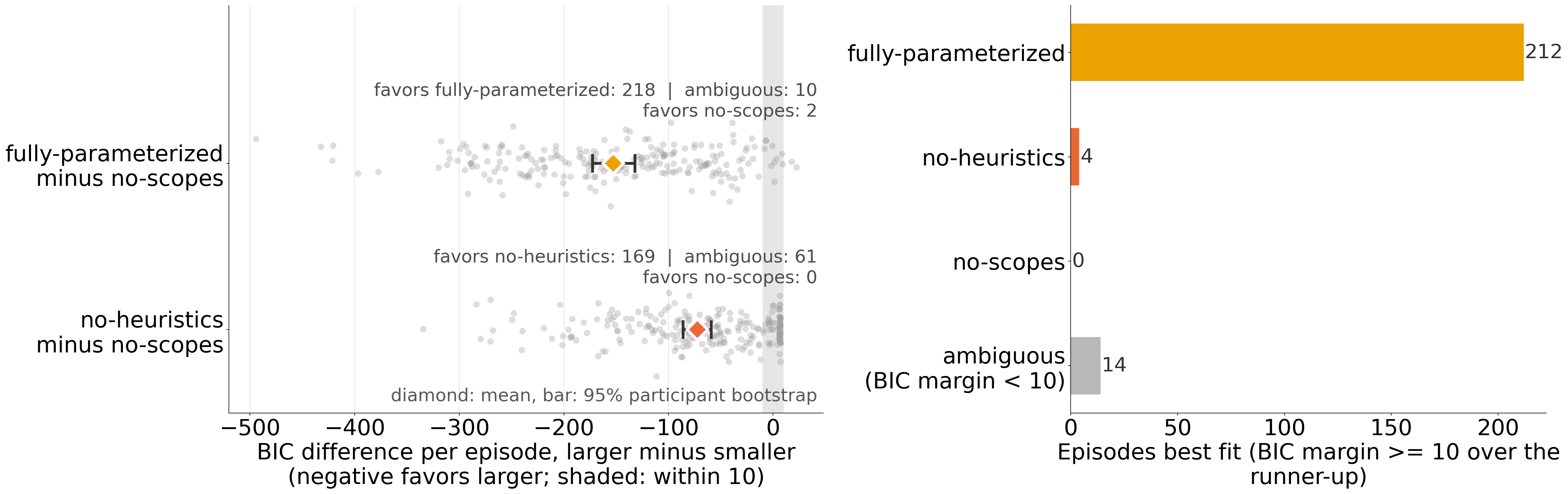}
    \caption{Distribution of difference (left plot) in BIC scores for the full and no-heuristics models, with the no-scopes model. Individual dots represent BIC differences for a specific trial, diamonds represent the mean values, with horizontal whiskers showing $95\%$ CI. A lower value indicates better fit. The plots suggest that our fully-parameterized model best fit the data on 212 of the 230 episodes (right plot). A model is considered as ``best fitting'' if it shows at least a $\Delta BIC \geq 10$ compared to the next best model, which is considered ``very strong'' evidence in favor of the winning model \citep{Kass1995Bayes}. Ambiguous fits are episodes where $\Delta BIC < 10$ between the top two models.}
    \label{fig:modelFitDistribution}
\end{figure}

\paragraph{Human Data Experiments.} We further extended this analysis to human data, where we compared the fit of the fully parameterized (biased) model to two ablated variants (Figure~\ref{fig:modelFitDistribution}): a \emph{no-heuristics} model, which sets the 4 heuristic bias parameters to 0, and a \emph{no-scopes} model, which additionally freezes the attentional cost parameter to 0. We scored each model's fit per episode using the Bayesian Information Criterion (BIC), as it effectively balances goodness-of-fit against model complexity (parameter count). To test if the BIC differences were reliable, we averaged the per-episode BIC difference between each pair of models within participants and tested whether it differed from zero with a Wilcoxon signed-rank test, Holm-corrected across the three comparisons; confidence intervals were obtained by bootstrapping participants. The fully parameterized model outperformed the no-heuristics model ($\Delta \mathrm{BIC} = -80.7$, 95\% CI [-90.3, -71.1]; Holm-adjusted $p < .001$) and the no-scopes model ($\Delta \mathrm{BIC} = -153.5$, 95\% CI [-173.1, -133.1]; $p < .001$), and the no-heuristics model outperformed the no-scopes model ($\Delta \mathrm{BIC} = -72.8$, 95\% CI [-86.5, -59.6]; $p < .001$). All three comparisons were significant, suggesting that the cost of attention and the heuristic biases each explain a distinct component of resource-rational behavior in our task.

A behavioral quirk of the no-scopes model is that in spite of having infinite attentional resources (zero attentional cost), it chooses to hide objects that are not relevant to a subtask. So, we extended our analysis to test how well a model with no bias for hiding task-irrelevant objects explains human behavior. For this experiment, a full-visibility model was defined by forcing all objects to remain visible to the subtask policy. Comparing the fit of this model to the no-scopes model revealed that the no-scopes model better fit the human data by a large margin ($\Delta \mathrm{BIC} = -862.9$, 95\% CI [-953.5, -775.4]; $p < .001$). This shows that even in the absence of attentional constraints, just a bias towards ignoring task-irrelevant objects can be beneficial to modeling human behavior.

Additionally, to evaluate our model's ability to capture human behavior, we used \OurMethod to estimate parameter values from individual human episodes and simulated the resulting policies (initialized with the fitted parameters) across twenty random seeds on each corresponding map (i.e., the same episodes used for fitting, so this is an in-sample check rather than an assessment of generalization to new episodes). We then compared the average collision rate across all episodes for each human participant against that of their fitted agent, aggregated over the corresponding episode rollouts ($N_{\text{episodes}} \times 20$). We found a strong correlation ($r=0.57$) between the human and simulated collision behavior, demonstrating that our approach reliably captures human behavioral trends.

Finally, to assess how well each model parameter captures individual differences, we measure and report parameter intraclass correlation coefficients ICC(1,$k$) \citep{Shrout1979Intraclass}, the reliability of a participant's parameter estimate averaged over their episodes (route means removed; $k \approx 5.9$ episodes each; 95\% CIs from a bootstrap over participants). Three of the four reward parameters presented good to moderate reliability \citep{Koo2016Guideline}: collision penalty (ICC(1,$k$) $= 0.82$, 95\% CI [0.64, 0.89]) and goal proximity cost ($0.81$ [0.70, 0.88]) showed good reliability, while attentional cost ($0.71$ [0.51, 0.82]) had moderate reliability. Goal-flag distance showed no between-participant variation because estimates for the parameter were close to 0 in 206 of 230 episodes, demonstrating a low preference for collecting flags across all participants. The heuristic weights were not reliable participant-level measures: the lead-vehicle inverse TTC reached $0.45$ [0.00, 0.66], $0.23$ [$-0.28$, 0.48] for number of vehicles in the goal path, $0.24$ [$-0.15$, 0.47] for closest-vehicle distance, and $0.25$ [$-0.22$, 0.50] for mean vehicle distance. The reward and cognitive cost parameters therefore characterize individual participants, whereas the heuristic weights either varied across episodes or could not be estimated precisely enough to distinguish participants, with the latter being more likely given the relatively low recoverability observed for heuristic weights in the simulation study.

%Wagenmakers, E.-J., & Brown, S. (2007). On the linear relation between the mean and the standard deviation of a response time distribution. Psychological Review, 114(3), 830–841. https://doi.org/10.1037/0033-295X.114.3.830
%Li, Chen & Zhu (2019), Variability: Human nature and its impact on measurement and statistical analysis, J. Sport Health Sci. 8(6):527–531 (https://doi.org/10.1016/j.jshs.2019.06.002)

\section{Limitations and Future Work}

Although our approach shows that accounting for attentional limits and heuristics, along with other behavioral parameters such as preference for risky behavior explains a significant portion of boundedly rational behavior in a complex continuous task, several key limitations remain. First, we use a 2D driving simulator with a discrete action space which may have limited real world ecological validity. The task was intentionally designed to strike a balance between complexity and experimenter control, and future studies can identify and address challenges for scaling up to real-world driving scenarios. Secondly, here, we focus on inferring agent cognitive profiles, such as risk preference and attention capacity, from demonstrated behavior. However, human behavior is also constrained by motor limitations, and models that include factors such as reaction-time delay~\citep{ma2006estimation,firoiu2018human} could better capture interactions between attention and motor execution~\citep{strayer2014measuring}.

Third, inferring latent profiles from behavioral choices presents challenges with parameter identifiability and hypothesis-space constraints. To address this, the forward model used in CCDIP could be extended to generate secondary behavioral measures, such as reaction times, eye movements, or even verbal reports, that vary with cognitive profiles but are not optimized. This extended model could then be inverted and used to better infer cognitive parameters by conditioning on the joint pattern of choices and process measures such as reaction-time~\citep{bogacz2006physics}, eye-tracking~\citep{callaway2024revealing} or think-aloud~\citep{xie2026think} data. Relatedly, because the trained model can cheaply simulate behavior under any profile in its training range, it could support simulation-based power analyses for experimental design. Finally, we did not compare \OurMethod to purely data-driven baselines such as behavioral cloning. Although we expect such models to better predict raw human actions given sufficient data, unlike \OurMethod, such models do not yield human-interpretable psychometric parameter estimates needed to understand human cognitive profiles and characterize individual differences.

\section{Conclusion}

The goal of this paper is to demonstrate how various reinforcement learning theories such as hierarchical policy design \citep{sutton1999MDPs,levy2017learning} and contextual models of decision making \citep{hallak2015Contextual} can be leveraged to operationalize and scale psychological principles of human decision making \citep{simon1957models,de2024bounded,griffiths2015Rational} to high-dimensional naturalistic settings, such as driving. Building on previous work on modeling attentional strategies in attention limited agents \citep{Ho2022People,Banerjee2025Estimating}, we present \OurMethod, an approach for dynamic inference of cognitive profiles for attention limited agents, from behavior. To validate our approach, we first showed that \OurMethod can accurately estimate cognitive profiles from simulated behavioral data on a 2D driving task, with known ground truth. We then performed an ablation study using human data, and demonstrated that attentional factors that drive biased and boundedly rational behavior are necessary for explaining human behavior in our task. Finally, we show that several of our cognitive profile parameters reliably capture inter-individual differences among human participants. These results suggest that \OurMethod can be used to scale up theory-driven and interpretable cognitive modeling to complex and naturalistic domains.

\clearpage

\subsection*{AI use statement}

We used generative AI tools to search for relevant related work (looking up literature for specific topics), aid and polish writing, and write experiment code.
We have not used generative AI tools for drafting sections of the paper, generating synthetic datasets, or providing mathematical claims.

We have reviewed all AI-assisted work. LLM-generated code was verified and tested for correctness by the first author. Test suites and extensive documentation for the code are part of the code repository. AI was only used to review human writing for clarity and not drafting text.

\subsection*{Reproducibility statement}

All implementation details for training (hyperparameters) the hierarchical deep reinforcement learning model, and the inference process have been provided in the appendix. Additionally, the complete code-base is available at \url{https://github.com/sounakban/CCDIP_Experiments.git}. And the data used here will be made available upon request.

\subsubsection*{Author Contributions}

Authors 1, 2, 4, 5, 6, and 7 were involved in the project conceptualization of and methodology development. The first author performed investigation, visualization, and data curation, analysis, and validation. The second, fifth, and last authors acquired funding and handled project administration, resource management, and supervision. The first, third, and last authors were responsible for writing the original draft of the manuscript. All authors contributed to review and editing.

\subsubsection*{Acknowledgments}

This work was supported by NSF Award \#2434192, ONR grant \#N00014-26-1-2380, and the TRI University Research Program.

\bibliography{references}

@inproceedings{suarez2025pufferlib,
  title={Pufferlib 2.0: Reinforcement learning at 1m steps/s},
  author={Suarez, Joseph},
  booktitle={Reinforcement Learning Conference},
  year={2025}
}

@article{lieder2017Strategy,
  title = {Strategy Selection as Rational Metareasoning.},
  author = {Lieder, Falk and Griffiths, Thomas L},
  year = 2017,
  journal = {Psychological review},
  volume = {124},
  number = {6},
  pages = {762},
  publisher = {American Psychological Association}
}

@article{huang2022cleanrl,
  author  = {Shengyi Huang and Rousslan Fernand Julien Dossa and Chang Ye and Jeff Braga and Dipam Chakraborty and Kinal Mehta and João G.M. Araújo},
  title   = {CleanRL: High-quality Single-file Implementations of Deep Reinforcement Learning Algorithms},
  journal = {Journal of Machine Learning Research},
  year    = {2022},
  volume  = {23},
  number  = {274},
  pages   = {1--18},
  url     = {http://jmlr.org/papers/v23/21-1342.html}
}

@misc{Suarez2024pufferlib,
    title        = {{PufferLib}: Fast and Sane Simplifying Reinforcement Learning for Complex Game Environments},
    author       = {Joseph Suarez},
    howpublished = {\url{https://github.com/PufferAI/PufferLib}},
    year         = {2024},
    note         = {GitHub repository}
}

@article{sutton1999MDPs,
  title = {Between {{MDPs}} and Semi-{{MDPs}}: {{A}} Framework for Temporal Abstraction in Reinforcement Learning},
  author = {Sutton, Richard S and Precup, Doina and Singh, Satinder},
  year = 1999,
  journal = {Artificial intelligence},
  volume = {112},
  number = {1-2},
  pages = {181--211},
  publisher = {Elsevier}
}

@book{simon1957models,
  title={Models of Man: Social and Rational},
  author={Simon, Herbert A.},
  year={1957},
  publisher={John Wiley \& Sons},
  address={New York, NY}
}

@article{Baker2009Action,
  title = {Action understanding as inverse planning},
  volume = {113},
  ISSN = {0010-0277},
  DOI = {10.1016/j.cognition.2009.07.005},
  number = {3},
  journal = {Cognition},
  publisher = {Elsevier BV},
  author = {Baker,  Chris L. and Saxe,  Rebecca and Tenenbaum,  Joshua B.},
  year = {2009},
  month = dec,
  pages = {329–349}
}

@InProceedings{schaul2015Universal,
  title = 	 {Universal Value Function Approximators},
  author = 	 {Schaul, Tom and Horgan, Daniel and Gregor, Karol and Silver, David},
  booktitle = 	 {Proceedings of the 32nd International Conference on Machine Learning},
  pages = 	 {1312--1320},
  year = 	 {2015},
  editor = 	 {Bach, Francis and Blei, David},
  volume = 	 {37},
  series = 	 {Proceedings of Machine Learning Research},
  address = 	 {Lille, France},
  month = 	 {07--09 Jul},
  publisher =    {PMLR},
  url = 	 {https://proceedings.mlr.press/v37/schaul15.html}
}

@article{BOTVINICK2009Hierarchically,
    title = {Hierarchically organized behavior and its neural foundations: A reinforcement learning perspective},
    journal = {Cognition},
    volume = {113},
    number = {3},
    pages = {262-280},
    year = {2009},
    note = {Reinforcement learning and higher cognition},
    issn = {0010-0277},
    doi = {https://doi.org/10.1016/j.cognition.2008.08.011},
    url = {https://www.sciencedirect.com/science/article/pii/S0010027708002059},
    author = {Matthew M. Botvinick and Yael Niv and Andrew G. Barto}
}

@misc{schulman2017PPO,
      title={Proximal Policy Optimization Algorithms}, 
      author={John Schulman and Filip Wolski and Prafulla Dhariwal and Alec Radford and Oleg Klimov},
      year={2017},
      eprint={1707.06347},
      archivePrefix={arXiv},
      primaryClass={cs.LG},
      url={https://arxiv.org/abs/1707.06347}, 
}

@misc{hallak2015Contextual,
  title = {Contextual {{Markov Decision Processes}}},
  author = {Hallak, Assaf and Castro, Dotan Di and Mannor, Shie},
  year = 2015,
  month = feb,
  number = {arXiv:1502.02259},
  eprint = {1502.02259},
  primaryclass = {stat.ML},
  publisher = {arXiv},
  doi = {10.48550/arXiv.1502.02259},
  archiveprefix = {arXiv}
}

@article{Banerjee2025Estimating,
  title={Estimating cognitive biases with attention-aware inverse planning},
  author={Banerjee, Sounak and Cornelisse, Daphne and Gopinath, Deepak and Sumner, Emily and DeCastro, Jonathan and Rosman, Guy and Vinitsky, Eugene and Ho, Mark},
  journal={Advances in Neural Information Processing Systems},
  volume={38},
  pages={14524--14550},
  year={2026}
}

@article{Ho2022People,
  title = {People construct simplified mental representations to plan},
  volume = {606},
  ISSN = {1476-4687},
  DOI = {10.1038/s41586-022-04743-9},
  number = {7912},
  journal = {Nature},
  publisher = {Springer Science and Business Media LLC},
  author = {Ho,  Mark K. and Abel,  David and Correa,  Carlos G. and Littman,  Michael L. and Cohen,  Jonathan D. and Griffiths,  Thomas L.},
  year = {2022},
  month = may,
  pages = {129–136}
}

@article{gershman2015computational,
    author = {Samuel J. Gershman  and Eric J. Horvitz  and Joshua B. Tenenbaum },
    title = {Computational rationality: {A} converging paradigm for intelligence in brains, minds, and machines},
    journal = {Science},
    volume = {349},
    number = {6245},
    pages = {273-278},
    year = {2015},
    doi = {10.1126/science.aac6076},
    eprint = {https://www.science.org/doi/pdf/10.1126/science.aac6076},
}

@article{griffiths2015Rational,
  title = {Rational {{Use}} of {{Cognitive Resources}}: {{Levels}} of {{Analysis Between}} the {{Computational}} and the {{Algorithmic}}},
  shorttitle = {Rational {{Use}} of {{Cognitive Resources}}},
  author = {Griffiths, Thomas L. and Lieder, Falk and Goodman, Noah D.},
  year = 2015,
  month = apr,
  journal = {Topics in Cognitive Science},
  volume = {7},
  number = {2},
  pages = {217--229},
  issn = {1756-8757, 1756-8765},
  doi = {10.1111/tops.12142},
  langid = {english}
}

@article{de2024bounded,
  title={Bounded rationality in choice theory: A survey},
  author={de Clippel, Geoffroy and Rozen, Kareen},
  journal={Journal of Economic Literature},
  volume={62},
  number={3},
  pages={995--1039},
  year={2024},
  publisher={American Economic Association 2014 Broadway, Suite 305, Nashville, TN 37203-2425}
}

@article{levy2017learning,
  title={Learning multi-level hierarchies with hindsight},
  author={Levy, Andrew and Konidaris, George and Platt, Robert and Saenko, Kate},
  journal={arXiv preprint arXiv:1712.00948},
  year={2017}
}

@article{Shrout1979Intraclass,
	author = {Shrout, P. E. and Fleiss, J. L.},
	title = {{Intraclass correlations: uses in assessing rater reliability}},
	journal = {Psychol. Bull.},
	volume = {86},
	number = {2},
	pages = {420--428},
	year = {1979},
	month = mar,
	issn = {0033-2909},
	publisher = {Psychol Bull},
	eprint = {18839484},
	doi = {10.1037//0033-2909.86.2.420}
}

@misc{kingma2017adam,
      title={Adam: A Method for Stochastic Optimization}, 
      author={Diederik P. Kingma and Jimmy Ba},
      year={2017},
      eprint={1412.6980},
      archivePrefix={arXiv},
      primaryClass={cs.LG},
      url={https://arxiv.org/abs/1412.6980}, 
}

@article{Koo2016Guideline,
	author = {Koo, Terry K. and Li, Mae Y.},
	title = {{A Guideline of Selecting and Reporting Intraclass Correlation Coefficients for Reliability Research}},
	journal = {Journal of Chiropractic Medicine},
	volume = {15},
	number = {2},
	pages = {155},
	year = {2016},
	month = mar,
	doi = {10.1016/j.jcm.2016.02.012}
}

@misc{winkel2024autoregressive,
      title={Autoregressive Policy Optimization for Constrained Allocation Tasks}, 
      author={David Winkel and Niklas Strauß and Maximilian Bernhard and Zongyue Li and Thomas Seidl and Matthias Schubert},
      year={2024},
      eprint={2409.18735},
      archivePrefix={arXiv},
      primaryClass={cs.AI},
      url={https://arxiv.org/abs/2409.18735}, 
}

@misc{zaheer2018deepsets,
      title={Deep Sets}, 
      author={Manzil Zaheer and Satwik Kottur and Siamak Ravanbakhsh and Barnabas Poczos and Ruslan Salakhutdinov and Alexander Smola},
      year={2018},
      eprint={1703.06114},
      archivePrefix={arXiv},
      primaryClass={cs.LG},
      url={https://arxiv.org/abs/1703.06114}, 
}

@misc{xie2026think,
      title={Think-Aloud Reshapes Automated Cognitive Model Discovery Beyond Behavior}, 
      author={Hanbo Xie and Akshay K. Jagadish and Lan Pan and Robert C. Wilson},
      year={2026},
      eprint={2605.05091},
      archivePrefix={arXiv},
      primaryClass={q-bio.NC},
      url={https://arxiv.org/abs/2605.05091}, 
}

@inproceedings{callaway2024revealing,
  title     = {Revealing Human Planning Strategies with Eye-Tracking},
  author    = {Callaway, Frederick and Yu, Miaomiao and Mattar, Marcelo G.},
  booktitle = {Proceedings of the 46th Annual Meeting of the Cognitive Science Society (CogSci 2024)},
  editor    = {Samuelson, Larissa and Frank, Stefan and Toneva, Mariya and Mackey, Allyson and Hazeltine, Eliot},
  volume    = {46},
  pages     = {4343--4349},
  year      = {2024},
  publisher = {Cognitive Science Society},
}

@article{Kass1995Bayes,
	author = {Kass, Robert E. and Raftery, Adrian E.},
	title = {{Bayes Factors}},
	journal = {J. Am. Stat. Assoc.},
	year = {1995},
	month = jun,
	issn = {1047-6572},
	publisher = {Taylor {\&} Francis Group},
	url = {https://www.tandfonline.com/doi/abs/10.1080/01621459.1995.10476572}
}

@article{simon1955behavioral,
  title = {A Behavioral Model of Rational Choice},
  author = {Simon, Herbert A},
  year = 1955,
  journal = {The Quarterly Journal of Economics},
  pages = {99--118}
}

@book{russell2019human,
  title={Human compatible: AI and the problem of control},
  author={Russell, Stuart},
  year={2019},
  publisher={Penguin Uk}
}

@article{collins2012much,
  title={How much of reinforcement learning is working memory, not reinforcement learning? A behavioral, computational, and neurogenetic analysis},
  author={Collins, Anne GE and Frank, Michael J},
  journal={European Journal of Neuroscience},
  volume={35},
  number={7},
  pages={1024--1035},
  year={2012},
}

@article{pyodide_2021,
  title={pyodide/pyodide},
  author={Droettboom, Michael and Chatham, Hood and Yurchak, Roman and Chua, Dexter and Choi, Gyeongjae and Schreiner, Henry and Abramowitz, Marc and Lachance, Will and Tandon, Madhur and Meyer, Jan Max and others},
  journal={Zenodo},
  year={2021}
}

@article{harris2020array,
  title={Array programming with NumPy},
  author={Harris, Charles R and Millman, K Jarrod and Van Der Walt, St{\'e}fan J and Gommers, Ralf and Virtanen, Pauli and Cournapeau, David and Wieser, Eric and Taylor, Julian and Berg, Sebastian and Smith, Nathaniel J and others},
  journal={Nature},
  volume={585},
  number={7825},
  pages={357--362},
  year={2020},
}

@article{ma2006estimation,
  title={Estimation of driver reaction time from car-following data: Application in evaluation of general motor--type model},
  author={Ma, Xiaoliang and Andr{\'e}asson, Ingmar},
  journal={Transportation research record},
  volume={1965},
  number={1},
  pages={130--141},
  year={2006},
  publisher={SAGE Publications Sage CA: Los Angeles, CA}
}

@article{firoiu2018human,
  title={At human speed: Deep reinforcement learning with action delay},
  author={Firoiu, Vlad and Ju, Tina and Tenenbaum, Josh},
  journal={arXiv preprint arXiv:1810.07286},
  year={2018}
}

@article{strayer2014measuring,
  title={Measuring cognitive distraction in the automobile ii: Assessing in-vehicle voice-based},
  author={Strayer, David L and Turrill, Jonna and Coleman, James R and Ortiz, Emily V and Cooper, Joel M},
  journal={Accident Analysis \& Prevention},
  volume={372},
  pages={379},
  year={2014}
}

@inproceedings{abbeel2004Apprenticeship,
  title = {Apprenticeship Learning via Inverse Reinforcement Learning},
  booktitle = {Proceedings of the {{Twenty-First International Conference}} on {{Machine Learning}}},
  author = {Abbeel, Pieter and Ng, Andrew Y.},
  year = 2004,
  series = {{{ICML}} '04},
  pages = {1},
  publisher = {Association for Computing Machinery},
  address = {Banff, Alberta, Canada},
  doi = {10.1145/1015330.1015430},
  isbn = {1-58113-838-5}
}

@article{botvinick2008Hierarchical,
  title = {Hierarchical Models of Behavior and Prefrontal Function},
  author = {Botvinick, Matthew M.},
  year = 2008,
  month = may,
  journal = {Trends in Cognitive Sciences},
  volume = {12},
  number = {5},
  pages = {201--208},
  issn = {13646613},
  doi = {10.1016/j.tics.2008.02.009},
  copyright = {https://www.elsevier.com/tdm/userlicense/1.0/},
  langid = {english}
}

@article{correa2023Humans,
  title = {Humans Decompose Tasks by Trading off Utility and Computational Cost},
  shorttitle = {Task Decomposition},
  author = {Correa, Carlos G. and Ho, Mark K. and Callaway, Frederick and Daw, Nathaniel D. and Griffiths, Thomas L.},
  year = 2023,
  journal = {PLOS Computational Biology},
  volume = {19},
  pages = {1--31}
}

@article{daw2005Uncertaintybased,
  title = {Uncertainty-Based Competition between Prefrontal and Dorsolateral Striatal Systems for Behavioral Control},
  author = {Daw, Nathaniel D. and Niv, Yael and Dayan, Peter},
  year = 2005,
  journal = {Nature neuroscience},
  volume = {8},
  number = {12},
  pages = {1704--1711},
  publisher = {Nature Publishing Group US New York}
}

@article{dietterich2000Hierarchical,
  title = {Hierarchical Reinforcement Learning with the {{MAXQ}} Value Function Decomposition},
  author = {Dietterich, Thomas G.},
  year = 2000,
  journal = {Journal of artificial intelligence research},
  volume = {13},
  pages = {227--303}
}

@inproceedings{dragan2013Legibility,
  title = {Legibility and Predictability of Robot Motion},
  booktitle = {2013 8th {{ACM}}/{{IEEE International Conference}} on {{Human-Robot Interaction}} ({{HRI}})},
  author = {Dragan, Anca D. and Lee, Kenton CT and Srinivasa, Siddhartha S.},
  year = 2013,
  pages = {301--308},
  publisher = {IEEE}
}

@article{ho2023Rational,
  title = {Rational {{Simplification}} and {{Rigidity}} in {{Human Planning}}},
  author = {Ho, Mark K. and Cohen, Jonathan D. and Griffiths, Thomas L.},
  year = 2023,
  month = nov,
  journal = {Psychological Science},
  volume = {34},
  number = {11},
  pages = {1281--1292},
  issn = {0956-7976, 1467-9280},
  doi = {10.1177/09567976231200547},
  langid = {english}
}

@article{lieder2020Resourcerational,
  title = {Resource-Rational Analysis: {{Understanding}} Human Cognition as the Optimal Use of Limited Computational Resources},
  shorttitle = {Resource-Rational Analysis},
  author = {Lieder, Falk and Griffiths, Thomas L.},
  year = 2020,
  journal = {Behavioral and brain sciences},
  volume = {43},
  pages = {e1},
  publisher = {Cambridge University Press}
}

@book{miller1960Plans,
  title = {Plans and the {{Structure}} of {{Behaviour}}},
  author = {Miller, George A and Eugene, Galanter and Pribram, Karl H},
  year = 1960,
  publisher = {Holt, Rinehart \& Winston}
}

@book{newell1972Human,
  title = {Human Problem Solving},
  author = {Newell, Allen and Simon, Herbert Alexander},
  year = 1972,
  volume = {104},
  publisher = {Prentice-hall Englewood Cliffs, NJ}
}

@inproceedings{shah2019Feasibility,
  title = {On the {{Feasibility}} of {{Learning}}, {{Rather}} than {{Assuming}}, {{Human Biases}} for {{Reward Inference}}},
  booktitle = {Proceedings of the 36th {{International Conference}} on {{Machine Learning}}},
  author = {Shah, Rohin and Gundotra, Noah and Abbeel, Pieter and Dragan, Anca},
  year = 2019,
  month = may,
  pages = {5670--5679},
  publisher = {PMLR},
  issn = {2640-3498},
  langid = {english}
}

@article{solway2014Optimal,
  title = {Optimal {{Behavioral Hierarchy}}},
  author = {Solway, Alec and Diuk, Carlos and C{\'o}rdova, Natalia and Yee, Debbie and Barto, Andrew G. and Niv, Yael and Botvinick, Matthew M.},
  year = 2014,
  month = aug,
  journal = {PLOS Computational Biology},
  volume = {10},
  number = {8},
  pages = {e1003779},
  publisher = {Public Library of Science},
  issn = {1553-7358},
  doi = {10.1371/journal.pcbi.1003779},
  langid = {english}
}

@book{sutton1998Reinforcement,
  title = {Reinforcement Learning: {{An}} Introduction},
  author = {Sutton, Richard S and Barto, Andrew G},
  year = 1998,
  volume = {1},
  publisher = {MIT press Cambridge}
}

@article{tversky1974Judgment,
  title = {Judgment under {{Uncertainty}}: {{Heuristics}} and {{Biases}}: {{Biases}} in Judgments Reveal Some Heuristics of Thinking under Uncertainty.},
  shorttitle = {Judgment under {{Uncertainty}}},
  author = {Tversky, Amos and Kahneman, Daniel},
  year = 1974,
  month = sep,
  journal = {Science},
  volume = {185},
  number = {4157},
  pages = {1124--1131},
  issn = {0036-8075, 1095-9203},
  doi = {10.1126/science.185.4157.1124},
  langid = {english}
}

@article{vanopheusden2023Expertise,
  title = {Expertise Increases Planning Depth in Human Gameplay},
  author = {{van Opheusden}, Bas and Kuperwajs, Ionatan and Galbiati, Gianni and Bnaya, Zahy and Li, Yunqi and Ma, Wei Ji},
  year = 2023,
  month = jun,
  journal = {Nature},
  volume = {618},
  number = {7967},
  pages = {1000--1005},
  publisher = {Nature Publishing Group},
  issn = {1476-4687},
  doi = {10.1038/s41586-023-06124-2},
  copyright = {2023 The Author(s), under exclusive licence to Springer Nature Limited},
  langid = {english}
}

@inproceedings{ziebart2008Maximum,
  title = {Maximum Entropy Inverse Reinforcement Learning.},
  booktitle = {Association for the {{Advancement}} of {{Artificial Intelligence}}},
  author = {Ziebart, Brian D. and Maas, Andrew L. and Bagnell, J. Andrew and Dey, Anind K.},
  year = 2008,
  volume = {8},
  pages = {1433--1438},
  publisher = {Chicago, IL, USA}
}

@inproceedings{evans2016Learning,
  title = {Learning the Preferences of Ignorant, Inconsistent Agents},
  booktitle = {Proceedings of the {{AAAI Conference}} on {{Artificial Intelligence}}},
  author = {Evans, Owain and Stuhlm{\"u}ller, Andreas and Goodman, Noah},
  year = 2016,
  volume = {30}
}

@article{zhi-xuan2020Online,
  title = {Online Bayesian Goal Inference for Boundedly Rational Planning Agents},
  author = {{Zhi-Xuan}, Tan and Mann, Jordyn and Silver, Tom and Tenenbaum, Josh and Mansinghka, Vikash},
  year = 2020,
  journal = {Advances in neural information processing systems},
  volume = {33},
  pages = {19238--19250}
}

@article{bogacz2006physics,
  title = {The Physics of Optimal Decision Making: {{A}} Formal Analysis of Models of Performance in Two-Alternative Forced-Choice Tasks},
  shorttitle = {The Physics of Optimal Decision Making},
  author = {Bogacz, Rafal and Brown, Eric and Moehlis, Jeff and Holmes, Philip and Cohen, Jonathan D.},
  year = 2006,
  journal = {Psychological Review},
  volume = {113},
  number = {4},
  pages = {700--765},
  publisher = {American Psychological Association},
  address = {US},
  issn = {1939-1471},
  doi = {10.1037/0033-295X.113.4.700}
}
\bibliographystyle{iclr2027_conference}

\clearpage
\appendix

\section{Task Environment}

The task involves driving a car down a road that contains \begin{inparaenum}[(1)]
    \item a finish line at the end of each map; 
    \item obstacles, including other cars, deer crossing the road, and landslides; 
    \item ice patches, which cause the agent to slip unpredictably for up to 2 seconds; 
    \item flags to be collected; and 
    \item attentional distractors such as railroads, traffic signals near intersections, and road signs.
\end{inparaenum} The task was designed to ensure that each observation frame would have both task-relevant and irrelevant objects, forcing attention-limited agents to choose a subset of objects relevant to the task at any point in time.

Other cars and deer are semi-intelligent: they accelerate and decelerate (or completely halt) to prevent collisions with objects in their path, with rates determined by time-to-collision, but cannot adapt if approached laterally or from behind. Ice patches and distractors increase task difficulty by increasing attentional demands. The flags provide intermediate, short-horizon goals in an otherwise long-horizon task (${\sim}2000$ environment steps per episode).

Each map (corresponding to an individual episode in the task environment) is represented as a 2D tile grid, where the number of rows represent the length of the maps, and the lane and boundary configurations are specified by the columns. For our experiments, we used a $1000 \times 8$ matrix, where the 8 columns consist of 4 road and 4 boundary (2 on each side) lanes. At any point in time, the agent can only observe a small slice of the map (a $12 \times 8$ tile window) around its position: 10 tiles ahead, and 1 tile behind. Dynamic objects that fall within 22 tile-rows of the agent vehicle are animated. 

The environment produces an observation matrix of shape $137 \times 7$, where the 7 feature dimensions provide the following information (in order):  the $x$ and $y$ location, the $v_x$ and $v_y$ velocity components, crashable and interactable flags, and an integer index identifying the object type for the 40 different objects (car type, road type, deer, road signs, etc.). The crashable and interactable flags indicate the effect of colliding with an object. Collision with crashable objects results in a crash (other cars, deer, and landslides), while interactable objects are associated with interaction events (collecting flags). 

The first row of the 137 observation rows, contains the observation vector for the agent controlled (ego) vehicle. The next 96 rows contain information about the road and boundary objects in each tile of the $12 \times 8$ window. The last 40 rows are dynamically populated based on the number of objects inside the active window. Our decision to reserve 40 rows for objects was based on empirical evidence from millions of simulation steps, where we found that a maximum of about 30 objects was present in any frame. However, we kept 10 additional buffer slots as a precautionary measure. Rows that do not contain objects contain `0'-padded values. All object positions and velocities are expressed relative to the ego.

\section{Policy Architecture}
\label{ref:policy-architecture}

The hierarchical agent is a combination of two independently trained \emph{actor-critic} networks: a subtask selection policy (SSP) and a low-level subtask policy (SP). Training was carried out using the CleanRL \citep{huang2022cleanrl} implementation of the Proximal Policy Optimization (PPO) algorithm \citep{schulman2017PPO}.

\subsection{Subtask Selection Policy}

The SSP is a $\theta$-conditioned actor-critic network, which itself contains two actor heads (one for choosing the subgoal coordinates, and one for choosing the scope mask) and a single critic head. The goal head and the critic are multilayer perceptrons (MLPs); the scope-mask head is a DeepSets network (Section~\ref{sec:app-SSP_impl_det}). The subgoal coordinates are chosen on a $4 \times 24$ grid, one column for each of the four lanes, and the forward distance divided into 24 bins.

The current subsection contains the following subsubsections, in order: Section~\ref{sec:app-SSP_impl_det} contains implementation details of the SSP that were crucial for training stability, Section~\ref{sec:app-SSP_alg} contains the actual algorithms for the forward pass and the training loop, Section~\ref{sec:app-SSP_func_gloss} contains descriptions for functions used in the algorithms, and finally, Section~\ref{sec:app-SSP_dim} specifies the network and variable dimensions.

% ---------------------------------------------------------------
% Notation & Block reward
% ---------------------------------------------------------------
\paragraph{Notation.}
The environment observation is $s \in \mathbb{R}^{N \times F}$, where $N{=}137$ and $F{=}7$. The N rows are indexed by row $0$ (the ego vehicle), $\mathcal{T}$ (tile rows) and $\mathcal{O}$ (object rows). The SSP, denoted $\mu$, attends to $K{=}6$ car slots (chosen based on empirical evidence from millions of simulation steps) and is conditioned on a reward-coefficient vector $\theta \in \mathbb{R}^{P}$, $P{=}6$, of which four entries are active (see below); the SP is denoted $\pi$, and $H$ is the sub-episode horizon. The per sub-episode reward for the SSP is expressed as

\begin{equation}
\label{eq:SSP-reward}
\begin{aligned}
R \;=\; -\,\theta_{\mathrm{coll}}\, n_{\mathrm{coll}} 
        \;-\; \theta_{\mathrm{att}}\, n_{\mathrm{steps}} \textstyle\sum_k m_k v_k
        \;-\; \theta_{\mathrm{prox}}\big(1 - \bar d_{g}\big)
        \;-\; \theta_{\mathrm{gflag}} \max\!\big(0,\, d_{g\to\mathrm{flag}} - d_{\mathrm{hinge}}\big),
\end{aligned}
\end{equation}

where the four active entries of $\theta$ are $(\theta_{\mathrm{coll}}, \theta_{\mathrm{att}}, \theta_{\mathrm{prox}}, \theta_{\mathrm{gflag}})$, with coefficients $\theta_{\mathrm{coll}}$ for the collision cost, $\theta_{\mathrm{att}}$ the attentional cost, $\theta_{\mathrm{prox}}$ the goal proximity cost, and $\theta_{\mathrm{gflag}}$ the cost for the distance of the goal from the flag in the scene. The other two entries of $\theta$ are not used in this work; they are fixed at $0$ during training and fitting, so they contribute nothing to $R$ and reach the network as constant zero inputs. 

$n_{\mathrm{coll}}$ is the number of collisions accumulated over the sub-episode and $n_{\mathrm{steps}}$ the number of steps in the sub-episode. $v_k$ indicates whether scope slot $k$ is assigned to a vehicle, and $m_k$ whether that slot is set to visible. This ensures the agent is penalized only for mask slots that are valid and visible. $\bar d_{g}$ denotes the goal's forward distance ahead of the agent, normalized to $[0,1]$ over the goal range $[d_{\min}, d_{\max}] = [0.2, 12]$\,m. $d_{g\to\mathrm{flag}}$ represents the Euclidean distance measured from the goal to the nearest flag in the observation window, when no flag is in view it is set to 0, so the term vanishes. $d_{\mathrm{hinge}}$ is a tolerance within which the goal–flag term is zero, it is smaller than the lane spacing (1.3 m), so only a goal in the flag's lane reaches zero. Finally, $z$ denotes the SSP's base input, built from $s$ and $\theta$.

\subsubsection{Implementation details}\label{sec:app-SSP_impl_det}

The SSP acts once per sub-episode (a variable-length block); reward accumulation freezes per env after its first sub-episode completion within a block, so each stored transition corresponds to exactly one decision's consequences.
% Bootstrap displacement. Because blocks stay open until all envs finish a sub-episode, fast envs drift 30–80 steps past their own termination; GAE therefore bootstraps from $V$ snapshotted at each env's actual sub-episode end ($V^{\mathrm{next}}$), not from the next block's start.

\paragraph{$\theta$-conditioning.} $\theta$ is resampled per environment episode, normalized (to $[-1,1]$) per coefficient over its training range, and appended to the observation. It is simultaneously used as the coefficients of the sub-episode reward, yielding a single policy conditioned on its own reward function. The normalization puts every coefficient on the scale of the other normalized input features, where the raw ranges differ by nearly two orders of magnitude, from $[0, 0.15]$ for $\theta_{\mathrm{att}}$ to $[0, 10]$ for $\theta_{\mathrm{coll}}$.

\paragraph{PPO updates.} The rollout buffer stores each block's base input $z$, the sampled action lane, dy-bin and mask $(\ell, b, m)$, its log-probability under the behavior policy, and the goal offset $\delta$ derived from the sampled goal $g$. During the update, $z$ is passed through the network again under the current parameters, but no part of the action is resampled: the stored action $(\ell, b, m)$ are supplied to the forward pass, which recomputes their log-probabilities and the policy entropy. The stored $\delta$ is likewise supplied rather than recomputed, so the mask head is conditioned on the goal that was actually executed. This is necessary because the action is factorized as $p(\ell \mid z)\,p(b \mid z)\,p(m \mid z, \delta)$; recomputing $\delta$ from a goal preferred by the updated parameters would evaluate the stored mask under a goal that was never taken, and the resulting importance ratio would not correspond to any sampled action. Only the old log-probability need be retained, as the corresponding logits are reconstructed exactly from the stored $z$ and actions.

\paragraph{Identity remap.} When the visible object set changes mid sub-episode, mask bits are re-associated with objects by persistent identity rather than by slot position, without a new SSP forward pass; objects entering the view default to hidden. An object that leaves and re-enters within one block recovers its original bit.

\paragraph{Masking semantics.} A car is visible to the SP if it occupies a valid slot and its Bernoulli bit is 1; invalid (empty) slots are forced visible so they contribute no gradient; cars beyond the $K$ nearest are excluded from candidacy and always hidden. Zeroed rows are indistinguishable from the padded empty object slots the SP saw throughout its own training.

\paragraph{Train/inference slot allocation.} One of the challenges with constrained allocation tasks is selection bias in early slots \citep{winkel2024autoregressive}. In our case, if scope slots are allocated to vehicles in the order of slot indices, slot 1 would be trained on the highest number of samples, slot 2 would be trained on fewer samples, while slot 6 would rarely be used because the occurrence of 6 vehicles in a single frame is a rare event. This would cause the network to incorrectly associate lower cognitive penalties with lower slot indices instead of the number of active slots. To get around this issue, mask slots were randomly assigned to vehicles at each SSP decision step. This was only used as a training-time debiasing device. At inference, slots are assigned to vehicles in a fixed order returned by a nearest-$K$ selection, so $p(a \mid s, \theta)$ is a well-defined function — required for likelihood-based fitting.

\paragraph{Permutation equivariance.} Under random slot allocation, the visible cars constitute a set whose ordering varies arbitrarily across decisions. A fixed-order MLP head would therefore have to learn that the slot index is uninformative, and no structural constraint binds a given logit to the car features in its slot rather than to the slot's position in the input. This motivates an architecture in which the required symmetry is enforced by construction rather than acquired during training: permuting the slots should permute the logits identically (permutation equivariance). DeepSets \citep{zaheer2018deepsets} satisfies this requirement by applying a shared encoder to each element of the set and aggregating the resulting embeddings through a symmetric pooling operation. In the present model, every slot is encoded by the same network, so the head can respond only to a car's features and not to its position in the input. The mean and maximum of the embeddings of the occupied slots are then concatenated with each slot's own embedding prior to scoring, so that each car is evaluated relative to the others present rather than in isolation.

\paragraph{Control flow.} Three boolean flags drive control flow in the training algorithms: \emph{subdone} marks the end of a sub-episode (goal reached or missed, or the horizon $H$ expired); \emph{envdone} marks the end of an environment episode (map completion or the time limit), after which the environment resets automatically; and \emph{objchange} marks a change in the observation's object-identity column. The per sub-episode \emph{done} flag written to the buffer is \emph{envdone} latched over that block.

\subsubsection{Algorithms}\label{sec:app-SSP_alg}

The algorithms for SSP single-step inference (Algorithm~\ref{alg:ssp-forward}) and for training the network through backpropagation (Algorithm~\ref{alg:train-ssp}) are provided below. Functions were abstracted away to improve readability of the algorithms. The function descriptions are provided in Section~\ref{sec:app-SSP_func_gloss}.

% ---------------------------------------------------------------
% Algorithm 1 — SSP forward pass
% ---------------------------------------------------------------
\begin{algorithm}
\caption{\textsc{SSPForward}: one $\theta$-conditioned goal--scope decision,
$p(\ell, b, m \mid z) = p(\ell \mid z)\,p(b \mid z)\,p(m \mid z, \delta)$}
\label{alg:ssp-forward}
\begin{algorithmic}[1]
\REQUIRE base input $z$, slot features $c$, player position $(x, y)$
\STATE $(\ell, b) \sim \textsc{GoalHead}(z)$
       \COMMENT{lane and forward-distance categoricals; argmax if deterministic}
\STATE $g \gets \textsc{GoalPosition}(\ell, b, x, y)$;\quad $\delta \gets g - (x, y)$
       \COMMENT{world goal and its ego-relative offset}
\STATE $u \gets \textsc{MaskHead}\big(c,\ \textsc{Context}(z, \delta)\big)$
       \COMMENT{permutation-equivariant per-slot logits}
\STATE $m_k \sim \mathrm{Bernoulli}(\sigma(u_k))$ for $k = 1 \dots K$
       \COMMENT{$m_k{=}1$: show car $k$ to the SP}
\STATE $V_\mu \gets \textsc{Critic}_{\mu}(z)$
       \COMMENT{goal-free value}
\RETURN $\big(g,\ \delta,\ \ell,\ b,\ m,\ \log p(\ell, b, m),\ V_\mu \big)$
\end{algorithmic}
\end{algorithm}

\newpage

% ---------------------------------------------------------------
% Algorithm 2 — SSP training
% ---------------------------------------------------------------
\begin{algorithm}
\caption{\textsc{TrainSSP}: PPO over sub-episode blocks against a frozen SP}
\label{alg:train-ssp}
\begin{algorithmic}[1]
\REQUIRE $B$ vectorized envs, stepped simultaneously with independent episode boundaries;
         frozen SP $\pi$; SSP $\mu$; buffers $(T, B, \cdot)$
\FOR{block $n = 1 \dots T$}
  \STATE resample $\theta_j \sim \mathcal{U}[\theta^{\min}, \theta^{\max}]$ for each env $j$
         whose episode ended during the previous block
         \COMMENT{per-episode, not per sub-episode: $\theta$ is the reward being optimized}
  \STATE $(z, c, v) \gets \textsc{BuildInput}(s, \theta)$;\quad $(x, y) \gets \textsc{PlayerPos}(s)$
         \COMMENT{cars fill the slots in random order (training only); $v_k$: slot $k$ holds a car}
  \STATE $(g, \delta, \ell, b, m, \log p, V) \gets \textsc{SSPForward}(z, c, x, y)$
    \COMMENT{snapshot; fixed for the whole block}
  \STATE $\bar d_g \gets \textsc{NormForward}(b)$;\quad
         $d_{g\to\mathrm{flag}} \gets \textsc{FlagDist}(\delta, s)$
         \COMMENT{goal terms of Eq.~\ref{eq:SSP-reward}, fixed for the block}
  \STATE $\tilde m \gets m$;\quad $n_{\mathrm{coll}} \gets 0$;\quad $n_{\mathrm{steps}} \gets 0$
         \COMMENT{$\tilde m$: live mask shown to the SP; $m$ stays the decision}
  \FOR{$t = 1 \dots H$}
    \STATE $s' \gets \textsc{ApplyMask}(s, \tilde m)$
           \COMMENT{hide masked-off and non-selected cars}
    \STATE $a \gets \arg\max \pi \big(\textsc{Augment}(s', g, \cdot)\big)$;\quad
           $s \gets$ step envs with $a$
    \STATE \textsc{AccumulateOutcomes}: $n_{\mathrm{coll}} \mathrel{+}=$ collisions,
           $n_{\mathrm{steps}} \mathrel{+}= 1$, for envs still in their first
           sub-episode of this block
    \STATE $(\mathrm{subdone}, \mathrm{objchange}) \gets \textsc{CheckTermination}(s, g)$
    \STATE $\tilde m_j \gets \textsc{RemapByIdentity}(m_j)$ for each env $j$ with $\mathrm{objchange}_j$
           \COMMENT{mask bits follow objects; entering objects hidden}
    \STATE $(z', \cdot, \cdot) \gets \textsc{BuildInput}(s_j, \theta_j)$;\quad
           $V^{\mathrm{next}}_j \gets \textsc{Critic}_{\mu}(z')$
           for each env $j$ where $\mathrm{subdone}_j$ fires for the first time
           \COMMENT{bootstrap at that env's own sub-episode end}
    \STATE $g_j \gets \textsc{SampleGoal}(s_j)$ for each env $j$ with $\mathrm{subdone}_j$
           \COMMENT{filler goal until the block closes; outcomes no longer accumulate}
    \IF{every env has completed a sub-episode}
      \STATE \textbf{break}
    \ENDIF
  \ENDFOR
  \STATE $R_n \gets \textsc{BlockReward}(\theta, n_{\mathrm{coll}}, n_{\mathrm{steps}}, m, v, \bar d_g, d_{g\to\mathrm{flag}})$
         \COMMENT{Eq.~\ref{eq:SSP-reward}}
  \STATE write $(z, \ell, b, \delta, m, \log p, V, R_n, \mathrm{done}, V^{\mathrm{next}})$
         to buffer slot $n$
\ENDFOR
\STATE compute advantages by GAE, bootstrapping from $V^{\mathrm{next}}$;\quad
       update $\mu$ with clipped PPO on the stored $(z, \ell, b, m)$, with $\delta$
       conditioning the mask head
\end{algorithmic}
\end{algorithm}

\newpage

% ---------------------------------------------------------------
% Function glossary
% ---------------------------------------------------------------
\subsubsection{Function glossary}\label{sec:app-SSP_func_gloss} 

\begin{description}
  \item[\textsc{GoalHead}$(z)$] Multilayer perceptron mapping the base input $z$ to $L + D$ logits, split into the lane and dy-bin categoricals.
  \item[\textsc{GoalPosition}$(\ell, b, x, y)$] World coordinates of the lane-$\ell$ center and forward-distance bin-$b$ center, clamped to the track.
  \item[{\textsc{MaskHead}$\big(\{c_k\}_{k=1}^{K},\; [\,z_{\setminus c};\, \delta\,]\big)$}] DeepSets head (see Section~\ref{sec:app-SSP_impl_det}) taking the per-slot car features $c_k$ and, as context, the base input with the car-slot block removed, concatenated with the goal offset $\delta$. A shared encoder is applied to every slot, and each slot is scored against mean- and max-pooled embeddings of the occupied slots together with the encoded context, yielding $K$ logits. Permutation-equivariant by construction.
  \item[\textsc{Critic}$_{\mu}(z)$] Multilayer perceptron mapping the base input $z$ to a scalar state value; goal-free, so that $V$ does not condition on the action.
  \item[\textsc{BuildInput}$(s, \theta)$] Selects the $K$ nearest cars, assigns them to the slots (in a fresh, uniformly random order at every training call, the debiasing device mentioned in Section~\ref{sec:app-SSP_impl_det}; and in a fixed order returned by the nearest-$K$ selection, at inference), encodes the observation (normalize positions and velocities, expand the kind index to a one-hot), gathers the selected slots' features with empty slots zeroed, and concatenates these with the nearest-flag features and $\theta$ rescaled to $[-1, 1]$, giving $z$. Also returns the slot-occupied indicators $v$.
  \item[\textsc{ApplyMask}$(s, m)$] Zeroes the observation rows of all cars not shown (masked-off slots and cars beyond the $K$ nearest) — indistinguishable to the SP from empty object slots.
  \item[\textsc{AccumulateOutcomes}] Adds this step's collision count to $n_{\mathrm{coll}}$ and one step to $n_{\mathrm{steps}}$, for environments that have not yet completed a sub-episode or ended an episode within the block.
  \item[\textsc{CheckTermination}$(s, g)$] Goal reached, goal missed, or horizon exceeded
    $\to$ \emph{subdone}; any change in the observation's object-identity column
    $\to$ \emph{objchange}.
  \item[\textsc{RemapByIdentity}$(m)$] Re-associates the decision's mask bits with persistent object identities (useful for keeping track of objects within sub-episodes) after the visible set changes; entering objects default to hidden. The result is the live mask $\tilde m$; $m$ itself is left unchanged, so the stored action matches its stored log-probability.
  \item[{\textsc{NormForward}$(b)$}] Forward distance of the center of bin $b$, normalized to $[0,1]$ over $[d_{\min}, d_{\max}]$; this is $\bar d_g$ in Equation~\ref{eq:SSP-reward}.
  \item[{\textsc{FlagDist}$(\delta, s)$}] Euclidean distance in meters from the goal (offset $\delta$) to the nearest flag in the observation $s$; $0$ when no flag is in view.
  \item[{\textsc{SampleGoal}$(s)$}] The random goal sampler used in SP training (Section~\ref{sec:app-SP_func_gloss}); used here only for filler goals after an environment's first sub-episode in a block.
  \item[\textsc{Context}$(z, \delta)$] Returns $z$ with the slot block removed, concatenated
    with the goal offset $\delta$.
  \item[\textsc{PlayerPos}$(s)$] Player world position, read from the observation's ego row.
  \item[\textsc{Augment}$(s', g, \cdot)$] The SP's trained input format, defined in
    Section~\ref{sec:app-SP_func_gloss}. The elided arguments — the running sub-episode step,
    the previous action, and the blend coefficient, which is held fixed during SSP
    training — are maintained by the block loop.
  \item[{\textsc{BlockReward}$(\theta, n_{\mathrm{coll}}, n_{\mathrm{steps}}, m, v, \bar d_g, d_{g\to\mathrm{flag}})$}] Per sub-episode reward expressed in Equation~\ref{eq:SSP-reward}.
\end{description}

\newpage
\subsubsection{Network and variable dimensions}\label{sec:app-SSP_dim}

The PPO training algorithm used for training the policy is a modified version of the CleanRL PPO implementation. For most training hyperparameters, the default CleanRL values were retained. Only the batch (86,400 steps) and mini-batch (5,400 steps) sizes had to be tuned, and a different network architecture was used.

\begin{table*}[h!]
\centering
\small
\caption{SSP network flow. $B$ is the batch (one row per environment per decision);
$K{=}6$ car slots, $E{=}46$ encoded features per entity, $N{=}137$ observation rows,
$P{=}6$ reward coefficients (4 active, 2 fixed at 0; see Notation). Activations: R $=$ ReLU, T $=$ Tanh.}
\label{tab:SSP-flow}
\begin{tabular}{@{}lllr@{}}
\toprule
Stage & Operation & Output shape & Params \\
\midrule
\multicolumn{4}{@{}l}{\emph{Input assembly} (\textsc{BuildInput})} \\
\quad raw observation      & from environment                       & $(B, 137, 7)$ / $(B, 959)$ & --- \\
\quad encode ($p$)         & normalize $+$ one-hot kind  & $(B, 137, 46) \to (B, 6302)$ & --- \\
\quad car slots ($c$)      & gather $K$ nearest car rows, zero invalid & $(B, 6, 46) \to (B, 276)$ & --- \\
\quad flag features ($f$)  & nearest-flag $[\mathds{1}, \Delta x, \Delta y]$ & $(B, 3)$ & --- \\
\quad $\theta$             & normalized to $[-1,1]$                 & $(B, 6)$ & --- \\
\quad concatenate          & $[\,p \mid c \mid f \mid \theta\,]$ & $\mathbf{(B, 6587)}$ & --- \\
\midrule
\multicolumn{4}{@{}l}{\emph{Goal head} (lane $+$ forward-distance categoricals)} \\
\quad goal.0 & Linear $6587 \to 128$, R & $(B, 128)$ & 843{,}264 \\
\quad goal.2 & Linear $128 \to 128$, R  & $(B, 128)$ & 16{,}512 \\
\quad goal.4 & Linear $128 \to 28$      & $(B, 28) = 4 \oplus 24$ & 3{,}612 \\
\quad        & $\mathrm{Cat}(\cdot_{1:4}),\ \mathrm{Cat}(\cdot_{5:28})$ $\to$ goal offset $\delta$ & $(B, 2)$ & --- \\
\addlinespace
\multicolumn{3}{@{}l}{\emph{subtotal}} & \textbf{863{,}388} \\
\midrule
\multicolumn{4}{@{}l}{\emph{Mask head} (\textsc{MaskHead}, DeepSets; permutation-equivariant)} \\
\quad enc.0     & Linear $46 \to 128$, R \ (shared, per slot)   & $(B, 6, 128)$ & 6{,}016 \\
\quad enc.2     & Linear $128 \to 128$, R \ (shared, per slot)  & $(B, 6, 128)$ & 16{,}512 \\
\quad pool      & mean and max over \emph{valid} slots          & $2 \times (B, 128)$ & --- \\
\quad ctx.0     & Linear $6313 \ (6587 - 276 + 2) \to 128$, R & $(B, 128)$ & 808{,}192 \\
\quad ctx.2     & Linear $128 \to 128$, R                       & $(B, 128)$ & 16{,}512 \\
\quad score.0   & Linear $512 \to 128$, R \ ($[e_k \mid \mathrm{mean} \mid \mathrm{max} \mid \mathrm{ctx}]$) & $(B, 6, 128)$ & 65{,}664 \\
\quad score.2   & Linear $128 \to 1$                            & $(B, 6, 1) \to (B, 6)$ & 129 \\
\quad           & $\mathrm{Bernoulli}(\sigma(\cdot))$           & $(B, 6)$ & --- \\
\addlinespace
\multicolumn{3}{@{}l}{\emph{subtotal}} & \textbf{913{,}025} \\
\midrule
\multicolumn{4}{@{}l}{\emph{Critic} (goal-free)} \\
\quad critic.0 & Linear $6587 \to 256$, T & $(B, 256)$ & 1{,}686{,}528 \\
\quad critic.2 & Linear $256 \to 256$, T  & $(B, 256)$ & 65{,}792 \\
\quad critic.4 & Linear $256 \to 256$, T  & $(B, 256)$ & 65{,}792 \\
\quad critic.6 & Linear $256 \to 1$       & $(B,)$      & 257 \\
\addlinespace
\multicolumn{3}{@{}l}{\emph{subtotal}} & \textbf{1{,}818{,}369} \\
\midrule
\multicolumn{3}{@{}l}{Buffers (lane centers $4$, dy-bin centers $24$)} & 28 \\
\multicolumn{3}{@{}l}{\textbf{SSP total}} & \textbf{3{,}594{,}810} \\
\bottomrule
\end{tabular}
\end{table*}

% ---------------------------------------------------------------
% Dimensions table
% ---------------------------------------------------------------
\begin{table}
\centering
\caption{Model and environment dimensions (production checkpoint).}
\label{tab:SSP-dimensions}
\begin{tabular}{llr}
\toprule
Symbol & Description & Value \\
\midrule
\multicolumn{3}{l}{\emph{Observation}} \\
$N$   & observation rows (1 ego $+$ 96 tiles $+$ $M$ objects) & 137 \\
$M$   & object slots                                          & 40  \\
$F$   & raw features per row                                  & 7   \\
$C$   & object-kind classes (one-hot)                         & 40  \\
$E$   & encoded features per row, $(F{-}1) + C$               & 46  \\
\midrule
\multicolumn{3}{l}{\emph{SSP}} \\
$K$   & car slots (Bernoulli mask outputs)                    & 6    \\
$P$   & reward coefficients in $\theta$ (4 active)            & 6    \\
$\dim z$ & base input, $(N + K)\,E + 3 + P$                   & 6587 \\
$L$   & lanes (goal categorical 1)                            & 4    \\
$D$   & forward-distance bins (goal categorical 2)            & 24   \\
      & goal-head output, $L + D$                             & 28   \\
      & mask-head context, $\dim z - KE + 2$                  & 6313 \\
      & goal-/mask-head hidden width                          & 128  \\
      & critic hidden width ($3$ layers)                      & 256  \\
\midrule
\multicolumn{3}{l}{\emph{Reward coefficients} (training ranges, sampled uniformly per episode)} \\
$\theta_{\mathrm{coll}}$  & collision cost                   & $[0, 10]$   \\
$\theta_{\mathrm{att}}$   & attentional cost (per step)      & $[0, 0.15]$ \\
$\theta_{\mathrm{prox}}$  & goal proximity cost              & $[0, 6]$    \\
$\theta_{\mathrm{gflag}}$ & goal--flag distance cost (per m) & $[0, 1.5]$  \\
---                       & two inactive coefficients (see Notation) & $[0, 0]$ \\
$d_{\mathrm{hinge}}$      & goal--flag tolerance (m)         & $0.5$       \\
\midrule
\multicolumn{3}{l}{\emph{Training and rollout}} \\
     & SP input (raw obs $+$ 6 scalars), $N \times F + 6$     & 965  \\
$|\mathcal{A}|$ & SP discrete actions                         & 9    \\
$H$   & sub-episode horizon (env steps)                       & 100  \\
$T$   & blocks per training iteration                         & 200  \\
$B$   & parallel environments                                 & 432 \\
\bottomrule
\end{tabular}
\end{table}

\clearpage

\subsection{Subtask Policy}

The SP is a goal-conditioned, discrete-action, actor-critic MLP policy trained with PPO against sub-episode goals issued by a hardcoded high-level policy, later replaced by the learned SSP.

The current subsection contains the following subsubsections, in order: Section~\ref{sec:app-SP_alg} contains the actual algorithms for the SP forward pass and the training loop, Section~\ref{sec:app-SP_func_gloss} contains function descriptions for functions used in the algorithms, and finally, Section~\ref{sec:app-SP_dim} specifies the network and variable dimensions.

% ---------------------------------------------------------------
% Notation (supplement)
% ---------------------------------------------------------------
\paragraph{Notation (SP).}
A goal $g = (x_g, y_g)$ is a lane center and a forward target position; each sub-episode lasts at most $H$ env steps. $c_{\mathrm{env}}$ denotes the per sub-episode environment-reward coefficient, $a^{-}$ the previous action, and $t$ the step index within the current sub-episode. The per-step reward is expressed as

% ---------------------------------------------------------------
% SP step reward
% ---------------------------------------------------------------
\begin{equation}
\label{eq:SP-reward}
r_t \;=\; \underbrace{\rho_{\mathrm{reach}}\,\mathds{1}[\mathrm{reach}]
      - \rho_{\mathrm{miss}}\,\mathds{1}[\mathrm{miss}]}_{r^{\mathrm{goal}}_t}
   \;+\; c_{\mathrm{env}}\, r^{\mathrm{env}}_t
   \;-\; c_{\mathrm{const}}
   \;-\; c_{\mathrm{switch}}\, \textsc{SwitchDist}(a_{t-1}, a_t),
\end{equation}
where \emph{reach} is entry into the goal radius, \emph{miss} is crossing the goal's
$y$-coordinate outside that radius, \emph{timeout} is reaching $H$ without either (which never occurred, because the agent always had a forward velocity). $c_{\mathrm{env}}$ is uniformly sampled at random (in the range $[0.0,1.0]$) at every sub-episode boundary and exposed to the policy in its observation and $r^{\mathrm{env}}_t \in \{0, -1\}$ is the environment reward, a sparse penalty signal: $-1$ at each collision step and $-1$ if the episode times out before the map is completed, $0$ otherwise, including on goal completion. Although the SP was trained on a range of $c_{\mathrm{env}}$ values, it was frozen to 0.1 for SSP training and rollout to ensure the SP was cautiously obedient. $c_{\mathrm{const}}$ was a small constant per-step cost added to ensure the policy remained motivated to reach the goal sooner rather than later. Finally, $c_{\mathrm{switch}}\, \textsc{SwitchDist}(a_{t-1}, a_t)$ was added to reduce action noise.

\subsubsection{Algorithms}\label{sec:app-SP_alg}

The algorithms for SP single-step inference (Algorithm~\ref{alg:ap-forward}) and for training the network through backpropagation (Algorithm~\ref{alg:train-ap}) are provided in this subsection. Functions were abstracted away to improve readability of the algorithms. The function descriptions are provided in Section~\ref{sec:app-SP_func_gloss}.
\begin{algorithm}
\caption{\textsc{SPForward}: goal-conditioned action selection}
\label{alg:ap-forward}
\begin{algorithmic}[1]
\REQUIRE augmented input $x = [\,x_{\mathrm{obs}} \mid x_{\mathrm{aux}}\,]$
\STATE $\tilde{s} \gets \textsc{Encode}(x_{\mathrm{obs}})$
       \COMMENT{$N$ entity rows, normalized and kind-expanded}
\STATE $h \gets \big[\textsc{EncodeEgo}(\tilde{s}_0);\ \textsc{EncodeTiles}(\tilde{s}_{\mathcal{T}});\
       \textsc{EncodeObjects}(\tilde{s}_{\mathcal{O}});\ \textsc{GoalFeatures}(x_{\mathrm{aux}})\big]$
       \COMMENT{shared per-entity encoders, max-pooled: permutation-invariant}
\STATE $a \sim \mathrm{Cat}\big(\textsc{Actor}(h)\big)$
       \COMMENT{argmax at evaluation / under the SSP}
\STATE $V_\pi \gets \textsc{Critic}_{\pi}(h)$
\RETURN $\big(a,\ \log p(a),\ V_\pi\big)$
\end{algorithmic}
\end{algorithm}

\begin{algorithm}
\caption{\textsc{TrainSP}: PPO over sub-episodes with externally sampled goals}
\label{alg:train-ap}
\begin{algorithmic}[1]
\REQUIRE $B$ vectorized envs (staggered start positions) with initial observation $s$;
         agent $\pi$; buffers $(S, B, \cdot)$
\STATE $g \gets \textsc{SampleGoal}(s)$;\quad $c_{\mathrm{env}} \gets \textsc{SampleBlend}()$;\quad
       $t \gets 0$;\quad $a^{-} \gets \textsc{Idle}$
       \COMMENT{trainer-side goal state; env is goal-agnostic}
\FOR{iteration $= 1, 2, \dots$}
  \FOR{step $= 1 \dots S$}
    \STATE $x \gets \textsc{Augment}(s, g, t, a^{-}, c_{\mathrm{env}})$
           \COMMENT{ego-position-masked obs $+$ 6 scalar features}
    \STATE $(a, \log p, V) \gets \textsc{SPForward}(x)$;\quad
           $s \gets$ step envs with $a$;\quad $t \gets t + 1$
    \STATE $(r^{\mathrm{goal}}, \mathrm{subdone}, \mathrm{reached}) \gets
           \textsc{GoalReward}(s, g, t)$
           \COMMENT{reach / miss / horizon-timeout}
    \STATE $r \gets r^{\mathrm{goal}} + c_{\mathrm{env}}\, r^{\mathrm{env}}
           - c_{\mathrm{const}} - c_{\mathrm{switch}}\, \textsc{SwitchDist}(a^{-}, a)$
           \COMMENT{Eq.~\ref{eq:SP-reward}}
    \STATE $a^{-} \gets a$, reset to \textsc{Idle} for envs with $\mathrm{envdone}$
           \COMMENT{previous action persists across sub-episode boundaries}
    \STATE $d \gets \mathrm{subdone} \vee \mathrm{envdone}$
           \COMMENT{the PPO/GAE done mask — no bootstrapping across sub-episodes}
    \STATE store $(x, a, \log p, V, r, d)$ in buffer slot
    \IF{$\mathrm{subdone}$ or $\mathrm{envdone}$}
      \STATE $g \gets \textsc{SampleGoal}(s)$;\quad $t \gets 0$;\quad
             $c_{\mathrm{env}} \gets \textsc{SampleBlend}()$
             \COMMENT{env state persists across sub-episode boundaries}
    \ENDIF
  \ENDFOR
  \STATE compute advantages by GAE using $d$ as the terminal mask;\quad
         update $\pi$ with clipped PPO
\ENDFOR
\end{algorithmic}
\end{algorithm}

\newpage
% ---------------------------------------------------------------
% Function glossary
% ---------------------------------------------------------------
\subsubsection{Function glossary}\label{sec:app-SP_func_gloss}
\begin{description}
  \item[\textsc{Encode}$(x_{\mathrm{obs}})$] Reshapes the observation component of the
    input into $N$ entity rows, normalizes positions and velocities, and expands the
    kind index into a one-hot vector, giving $\tilde{s} \in \mathbb{R}^{N \times E}$.
  \item[\textsc{EncodeEgo}$(\tilde{s}_0)$] Multilayer perceptron applied to the ego row
    alone; no pooling is required for a single entity.
  \item[\textsc{EncodeTiles}$(\tilde{s}_{\mathcal{T}})$] Shared multilayer perceptron
    applied independently to each tile row, followed by max-pooling over $\mathcal{T}$.
  \item[\textsc{EncodeObjects}$(\tilde{s}_{\mathcal{O}})$] Shared multilayer perceptron
    applied independently to each object row, followed by max-pooling over $\mathcal{O}$;
    permutation-invariant by construction.
  \item[\textsc{GoalFeatures}$(x_{\mathrm{aux}})$] The six appended scalars, with the goal offset rescaled to visible-window units to match the encoder's normalization.
  \item[\textsc{SampleGoal}$(s)$] Hardcoded high-level policy: a uniformly random lane
    center $x_g$ and $y_g = y - \Delta y$ with $\Delta y \sim
    \mathcal{U}[d_{\min}, d_{\max}]$, clamped to the track.
  \item[\textsc{SampleBlend}$()$] Draws $c_{\mathrm{env}} \sim
    \mathcal{U}[c^{\min}_{\mathrm{env}}, c^{\max}_{\mathrm{env}}]$ per sub-episode.
  \item[\textsc{Augment}$(s, g, t, a^{-}, c_{\mathrm{env}})$] Zeroes the ego's absolute
    position in $s$ and appends 
    \begin{equation*}
        [\Delta x_g,\ \Delta y_g,\ t/H,\mathrm{lat}(a^{-}), \mathrm{lon}(a^{-}),\ c_{\mathrm{env}}],
    \end{equation*} where $\mathrm{lat}, \mathrm{lon} \in \{-1, 0, +1\}$ are the previous action's lateral and longitudinal components.
  \item[\textsc{GoalReward}$(s, g, t)$] Terminal goal outcome (Eq.~\ref{eq:SP-reward},
    first term) and the sub-episode termination flag (reach, miss, horizon, or
    episode end).
  \item[\textsc{SwitchDist}$(a, a')$] $\lvert \mathrm{lat}(a) - \mathrm{lat}(a') \rvert + \lvert \mathrm{lon}(a) - \mathrm{lon}(a') \rvert \in \{0, \dots, 4\}$ — penalizes
    oscillation between opposing actions.
  \item[\textsc{Actor}, \textsc{Critic}$_{\pi}$] MLP heads over the concatenated representation.
  \item[\textsc{Idle}] The no-op action of the nine-action set; used as the previous-action
    value before any action has been taken and after an environment reset.
\end{description}

\newpage

\subsubsection{Network and variable dimensions}\label{sec:app-SP_dim}

The PPO training algorithm used for training the policy is a modified version of the CleanRL PPO implementation. For most training hyperparameters, the default CleanRL values were retained. Only the batch (110,592 steps), mini-batch (512 steps), and network sizes (details below) and the learning rate (1e-3) had to be tuned.

\begin{table*}[h!]
\centering
\small
\caption{SP network flow. The entity encoder is shared across tiles and across objects
and max-pooled, giving permutation invariance within each group. Activations:
R $=$ ReLU, T $=$ Tanh. Layers use orthogonal initialization
($\sqrt{2}$ gain; $1.0$ on the value output, $0.01$ on the policy output).}
\label{tab:SP-flow}
\begin{tabular}{@{}lllr@{}}
\toprule
Stage & Operation & Output shape & Params \\
\midrule
\multicolumn{4}{@{}l}{\emph{Input assembly} (\textsc{Augment})} \\
\quad masked observation & ego absolute $x, y$ zeroed          & $(B, 959)$ & --- \\
\quad appended scalars   & $[\Delta x_g, \Delta y_g, t/H, \mathrm{lat}(a^-), \mathrm{lon}(a^-), c_{\mathrm{env}}]$ & $(B, 6)$ & --- \\
\quad                    & concatenate                          & $\mathbf{(B, 965)}$ & --- \\
\midrule
\multicolumn{4}{@{}l}{\emph{Entity encoder} (operates on the $959$-dim observation slice)} \\
\quad reshape / expand & $(B, 137, 7) \to$ normalize $+$ one-hot & $(B, 137, 46)$ & --- \\
\quad ego.0/.2   & Linear $46 \to 64$, R; Linear $64 \to 64$ \ (row $0$)      & $(B, 64)$  & 7{,}168 \\
\quad tile.0/.2  & Linear $46 \to 256$, R; Linear $256 \to 256$ \ (rows $1..96$) & $(B, 96, 256)$ & 77{,}824 \\
\quad            & max-pool over tile rows                                     & $(B, 256)$ & --- \\
\quad obj.0/.2   & Linear $46 \to 256$, R; Linear $256 \to 256$ \ (rows $97..136$) & $(B, 40, 256)$ & 77{,}824 \\
\quad            & max-pool over object rows                                   & $(B, 256)$ & --- \\
\quad concat     & $64 + 256 + 256$                                            & $(B, 576)$ & --- \\
\quad re-append  & $+$ 6 scalars (goal offset rescaled by $8.0, 11.0$)         & $\mathbf{(B, 582)}$ & 2 \\
\addlinespace
\multicolumn{3}{@{}l}{\emph{subtotal}} & \textbf{162{,}818} \\
\midrule
\multicolumn{4}{@{}l}{\emph{Actor}} \\
\quad actor.0 & Linear $582 \to 256$, T & $(B, 256)$ & 149{,}248 \\
\quad actor.2 & Linear $256 \to 256$, T & $(B, 256)$ & 65{,}792 \\
\quad actor.4 & Linear $256 \to 9$      & $(B, 9)$   & 2{,}313 \\
\quad         & $\mathrm{Cat}(\cdot)$   & $(B,)$     & --- \\
\addlinespace
\multicolumn{3}{@{}l}{\emph{subtotal}} & \textbf{217{,}353} \\
\midrule
\multicolumn{4}{@{}l}{\emph{Critic}} \\
\quad critic.0 & Linear $582 \to 256$, T & $(B, 256)$ & 149{,}248 \\
\quad critic.2 & Linear $256 \to 256$, T & $(B, 256)$ & 65{,}792 \\
\quad critic.4 & Linear $256 \to 1$      & $(B,)$      & 257 \\
\addlinespace
\multicolumn{3}{@{}l}{\emph{subtotal}} & \textbf{215{,}297} \\
\midrule
\multicolumn{3}{@{}l}{\textbf{SP total}} & \textbf{595{,}468} \\
\bottomrule
\end{tabular}
\end{table*}

\newpage

% ---------------------------------------------------------------
% Dimensions table
% ---------------------------------------------------------------
\begin{table}
\centering
\caption{SP dimensions and training constants (production checkpoint).}
\label{tab:SP-dimensions}
\begin{tabular}{llr}
\toprule
Symbol & Description & Value \\
\midrule
\multicolumn{3}{l}{\emph{Observation}} \\
      & raw obs, $N \times F$ flattened                      & 959 \\
      & tile rows / object rows                              & 96 / 40 \\
      & augmented input, raw $+$ 6 scalars                   & 965 \\
\midrule
\multicolumn{3}{l}{\emph{Networks}} \\
      & ego encoder ($E \to \cdot$)                          & 64  \\
      & tile encoder, shared, max-pooled ($E \to \cdot$)     & 256 \\
      & object encoder, shared, max-pooled ($E \to \cdot$)   & 256 \\
      & encoder output ($64 + 256 + 256$), $+6$ scalars      & 582 \\
      & actor/critic hidden width ($2$ layers, tanh)         & 256 \\
$|\mathcal{A}|$ & discrete actions                           & 9   \\
\midrule
\multicolumn{3}{l}{\emph{Sub-episodes and reward}} \\
$H$   & sub-episode horizon (env steps)                      & 100 \\
      & goal radius (m)                                      & 1.0 \\
$[d_{\min}, d_{\max}]$ & goal forward-distance range (m)     & $[0.2, 12]$ \\
$[c^{\min}_{\mathrm{env}}, c^{\max}_{\mathrm{env}}]$ & env-reward blend range & $[0.0, 1.0]$ \\
$c_{\mathrm{const}}$  & per-step living penalty              & 0.005 \\
$c_{\mathrm{switch}}$ & action-switch coefficient            & 0.007 \\
$\rho_{\mathrm{reach}}$ & reach reward                       & 0 \\
$\rho_{\mathrm{miss}}$  & miss penalty                       & 0.3 \\
% $\rho_{\mathrm{trunc}}$ & truncation penalty                 & 0 \\
\midrule
\multicolumn{3}{l}{\emph{Training and rollout}} \\
$S$   & rollout length (steps per training iteration)         & 256 \\
$B$   & parallel environments                                 & 432 \\
\bottomrule
\end{tabular}
\end{table}

\newpage

% ---------------------------------------------------------------
% Heuristic scope selection
% ---------------------------------------------------------------
\section{Heuristic Scope Selection}
\label{sec:app-heuristic-inference}

When the model is fitted to human drivers, the SSP's scope choice is adjusted by four heuristics: simple scores derived from the features of a candidate scope, such as whether it includes the car ahead that the agent is approaching. Each score is multiplied by a weight and added to the SSP's log-probability of that scope, and the results are renormalized over the scopes available at that step. Neither network is retrained: the heuristics act only on the trained SSP's output probabilities. The weights are fitted for each human episode together with $\theta$, within fixed bounds. With every weight at zero, the model is exactly the trained SSP.

The current section contains the following subsections, in order: Section~\ref{sec:app-HI_choice} gives the reweighted subtask choice, Section~\ref{sec:app-HI_features} defines the four heuristics, and Section~\ref{sec:app-HI_bounds} explains how the weight bounds were set.

\paragraph{Notation.} Symbols not defined here keep their meaning from previous sections. At step $t$, with observation $s_t$, the candidate goals $g \in \mathcal{G}$ are the $L \cdot D = 96$ cells of the lane $\times$ forward-distance grid, and $\delta_x(g)$ is a goal's lateral offset from the ego. $p_\mu(g \mid s_t, \theta) = p(\ell \mid z)\,p(b \mid z)$ is the SSP goal-head probability of the goal with lane $\ell$ and bin $b$. $v_k = 1$ if slot $k$ holds a car, and $n_t = \sum_k v_k$. A scope mask $m \in \{0,1\}^K$ shows the car in slot $k$ to the SP when $m_k = 1$; a car is \emph{shown} when $m_k v_k = 1$. $\mathcal{M}_t$ is the set of candidate masks: all $2^{n_t}$ visibility patterns of the occupied slots, with empty slots fixed to $1$. $u_k(g)$ is the mask-head logit of slot $k$ under goal $g$ (Algorithm~\ref{alg:ssp-forward}), and $\sigma(u) = 1/(1 + e^{-u}) = e^{u}/(1 + e^{u})$. For the car in slot $k$, $\Delta x_k$ and $\Delta y_k$ are its lateral offset and forward gap from the ego (m; $\Delta y_k > 0$ means ahead), and $\Delta \dot y_k$ is the rate of change of that gap ($\Delta \dot y_k < 0$ when the ego is closing on the car). The heuristics are $f_j(m, g, s_t)$ for $j \in \{\mathrm{ttc}, \mathrm{path}, \min, \mathrm{mean}\}$, $J = 4$, with weights $w_j \in [-\beta_j, \beta_j]$ collected in $\mathbf{w}$.

% ---------------------------------------------------------------
% Reweighted subtask choice
% ---------------------------------------------------------------
\subsection{Reweighted subtask choice}\label{sec:app-HI_choice}

At step $t$, the SSP is evaluated for every goal, without sampling: the goal head gives $p_\mu(g \mid s_t, \theta)$, and the mask head, conditioned on that goal's offset, gives the logits $u_k(g)$. The SSP's log-probability of a candidate mask is

\begin{equation}
\label{eq:HI-ubeh}
U^{\mathrm{beh}}_t(m \mid g) \;=\; \sum_{k=1}^{K} v_k \Big[\, m_k\, u_k(g) \;-\; \log\!\big(1 + e^{u_k(g)}\big) \Big].
\end{equation}

For an occupied slot, the bracket equals $\log \sigma(u_k)$ when the car is shown and $\log\big(1 - \sigma(u_k)\big)$ when it is hidden, so $U^{\mathrm{beh}}_t$ is the log-probability that the mask head's independent Bernoulli draws (Algorithm~\ref{alg:ssp-forward}, line 4) produce exactly $m$.

The weighted heuristics are added to this score, and the result is renormalized over the candidate masks:

\begin{equation}
\label{eq:HI-q}
q_t(m \mid g) \;=\; \frac{\exp\!\big(U^{\mathrm{beh}}_t(m \mid g) + \sum_{j} w_j\, f_j(m, g, s_t)\big)}
{\sum_{m' \in \mathcal{M}_t} \exp\!\big(U^{\mathrm{beh}}_t(m' \mid g) + \sum_{j} w_j\, f_j(m', g, s_t)\big)},
\qquad m \in \mathcal{M}_t.
\end{equation}

Since $U^{\mathrm{beh}}_t(m \mid g)$ is the logarithm of the mask head's probability of $m$, written $p_\mu(m \mid g)$, and the denominator of Equation~\ref{eq:HI-q} is the same for every $m$, $q_t(m \mid g) \propto p_\mu(m \mid g)\, \exp\!\big(\sum_j w_j f_j(m, g, s_t)\big)$: each scope's SSP probability is multiplied by a factor that grows with its weighted heuristic score, so the heuristics shift the SSP's scope preferences rather than replace them. A subtask is then chosen with probability

\begin{equation}
\label{eq:HI-rho}
\rho_t(g, m) \;=\; p_\mu(g \mid s_t, \theta)\; q_t(m \mid g),
\end{equation}

that is, a goal from the unchanged goal head and a scope for that goal from $q_t$. Because $q_t$ sums to one for each goal, the heuristics change which cars are attended under a given goal, but not how likely each goal is. $\rho_t$ takes the place of the SSP's subtask distribution wherever a new subtask can begin, both in the likelihood of a human episode and when fitted drivers are simulated, and it is the only place where $\theta$ and $\mathbf{w}$ enter the model.

Three properties follow from these definitions.
\begin{itemize}
  \item \textbf{The heuristic-free model is the special case $\mathbf{w} = 0$.} The products of independent Bernoulli probabilities over the occupied slots already sum to one over $\mathcal{M}_t$, so at $\mathbf{w} = 0$ the denominator of Equation~\ref{eq:HI-q} equals $1$ and $q_t$ is exactly the mask head's distribution.
  \item \textbf{Two of the heuristics act on each car separately.} $f_{\mathrm{ttc}}$ and $f_{\mathrm{path}}$ add up a score for each shown car: $f_j = \sum_k m_k v_k\, c_{jk}$, where $c_{jk}$ is the score of the car in slot $k$ on heuristic $j$. For $f_{\mathrm{path}}$, $c_{jk} = 1$ if the car lies in the goal's path and $0$ otherwise; for $f_{\mathrm{ttc}}$, $c_{jk}$ is the car's inverse time-to-collision if it is the lead car and $0$ otherwise. Adding $w_j f_j$ to $U^{\mathrm{beh}}_t$ adds $w_j c_{jk}$ to the logit $u_k(g)$ of each shown car, so each car is still shown or hidden independently of the others, now with probability $\sigma\big(u_k(g) + w_j c_{jk}\big)$ of being shown. A car with $c_{jk} = 0$ keeps the mask head's probability.
  \item \textbf{Two of the heuristics act on the cars jointly.} How much showing one car changes $f_{\min}$ or $f_{\mathrm{mean}}$ depends on which other cars are shown. For example, with car A at $10$\,m and car B at $5$\,m, showing A raises $f_{\min}$ from $0$ to $10$ when B is hidden, but leaves it at $5$ when B is shown, so a positive $w_{\min}$ favors showing A only when B is hidden. The cars therefore cannot be shown or hidden independently, and $q_t$ is computed by evaluating Equation~\ref{eq:HI-q} for every candidate mask, at most $2^K = 64$ of them.
  
\end{itemize}

% ---------------------------------------------------------------
% The four heuristics
% ---------------------------------------------------------------
\subsection{The four heuristics}\label{sec:app-HI_features}

Each heuristic reads the positions and velocities of the cars in the $K$ slots from the full, unmasked observation; the mask $m$ only decides which of those cars count. None of the four depends on $\theta$ or $\mathbf{w}$, so they are computed once per episode. Table~\ref{tab:HI-features} gives the definitions and the bounds on their weights (Section~\ref{sec:app-HI_bounds}).

\begin{table}[ht]
\centering
\caption{The four heuristics. ``Goal'' marks a heuristic that depends on the goal; ``per car'' marks one that is a sum of per-car values over the shown cars (Section~\ref{sec:app-HI_choice}); $\beta_j$ is the bound on its weight.}
\label{tab:HI-features}
\begin{tabular}{@{}lp{0.52\linewidth}ccc@{}}
\toprule
Heuristic & Value for mask $m$ & Goal & Per car & $\beta_j$ \\
\midrule
$f_{\mathrm{ttc}}$ & $m_{k^*} \cdot \big(-\Delta \dot y_{k^*} / \Delta y_{k^*}\big)$, where $k^*$ is the nearest car (smallest $\Delta y_k$) among the occupied slots with $|\Delta x_k| < 0.65$\,m, $\Delta y_k > 0$ and $\Delta \dot y_k < 0$; $0$ if no car qualifies & no & yes & 7.880 \\
$f_{\mathrm{path}}$ & $\sum_k m_k v_k\; \mathbb{I}\big[\mathrm{sgn}\,\Delta x_k = \mathrm{sgn}\,\delta_x(g)\big]\; \mathbb{I}\big[|\Delta x_k| \le |\delta_x(g)|\big]$ & yes & yes & 5.396 \\
$f_{\min}$ & $\min_{k:\, m_k v_k = 1} \sqrt{\Delta x_k^2 + \Delta y_k^2}$; $0$ if no car is shown & no & no & 0.668 \\
$f_{\mathrm{mean}}$ & mean of $\sqrt{\Delta x_k^2 + \Delta y_k^2}$ over $\{k : m_k v_k = 1\}$; $0$ if no car is shown & no & no & 0.668 \\
\bottomrule
\end{tabular}
\end{table}

\paragraph{Inverse time-to-collision ($f_{\mathrm{ttc}}$).} The lead car is the nearest car ahead that lies laterally within half a lane width of the ego ($0.65$\,m, half the $1.3$\,m lane spacing) and that the ego is closing on. Its closing speed divided by its gap is the inverse of the time until the two cars would touch. A positive weight therefore raises the probability of showing the lead car, more strongly the sooner the collision would occur.

\paragraph{Cars in the goal's path ($f_{\mathrm{path}}$).} The number of shown cars that lie on the goal's side of the ego and laterally no farther out than the goal, that is, in the lateral band a move toward that goal would cross. Only lateral position is used, so cars behind the ego count as well. It is the only heuristic that depends on the goal, so it can favor different cars under different goals.

\paragraph{Closest and mean distance ($f_{\min}$, $f_{\mathrm{mean}}$).} The straight-line distance from the ego to the nearest shown car, and the average distance to the shown cars. Both are $0$ for the scope that shows no car, which is their lowest possible value, so a weight of either sign also changes the probability of attending to no car: a positive weight lowers it and a negative weight raises it.

% ---------------------------------------------------------------
% Weight bounds
% ---------------------------------------------------------------
\subsection{Weight bounds}\label{sec:app-HI_bounds}

The bounds keep the heuristics from deciding the scope by themselves, which would leave the fitted model no longer using the SSP's preferences. They are sized against the SSP's own scores. A \emph{decision} $i$ is one (step, goal) pair with at least two candidate masks; $S_i$ is the spread of $U^{\mathrm{beh}}_t$ across its candidates (best minus worst, in nats), and $\Delta f_{j,i}$ is the range of heuristic $j$ across them. The bound is

\begin{equation}
\label{eq:HI-bound}
\beta_j \;=\; Q_{0.75}\Big(\Big\{\, \frac{S_i}{2 J\, \Delta f_{j,i}} \;:\; \Delta f_{j,i} > 0 \,\Big\}\Big),
\end{equation}

where $Q_{0.75}$ is the 75th percentile over decisions. Each ratio is the weight at which heuristic $j$ alone moves decision $i$'s scores by an equal one-$J$th share of half the SSP's best-to-worst spread; dividing by the heuristic's own range converts that share of score into a weight, since a meter of distance and a count of cars are different units. At the 75th percentile, each heuristic can reach its share in three quarters of the decisions in which it varies. $f_{\min}$ and $f_{\mathrm{mean}}$ receive the same bound because, at every decision, both range from $0$ (no car shown) to the distance of the farthest single car (only that car shown).

The bounds were computed once, from 216,480 decisions in 200 steps of each of 12 human episodes, with $\theta$ at the mean of the values fitted to human episodes without heuristics; the spread $S_i$ changes little across the trained range of $\theta$, so the bounds are a property of the trained mask head. With every weight at its bound and all four pushing in the same direction, the heuristics can move a decision's scores by a median of $0.67$ times its spread, and a single heuristic at its bound can reverse the SSP's ordering of its most and least preferred scopes in at most 8.9\% of decisions.

% ---------------------------------------------------------------
% Parameter estimation
% ---------------------------------------------------------------
\section{Parameter Estimation}
\label{sec:app-param-estimation}

For each of the 230 recorded human episodes (39 participants, up to six routes), we estimate the context ($\theta$) and heuristic ($\mathbf{w}$) parameter values under which the frozen hierarchical policy best explains the human's actions. Each episode's log-likelihood is maximized with exact gradients.

% ---------------------------------------------------------------
% Episode likelihood
% ---------------------------------------------------------------
\subsection{Episode likelihood}\label{sec:app-PE_likelihood}

The driver's subtask $(g, m)$ is never recorded, so the likelihood treats it as the hidden state of a Hidden Markov Model and sums over it with a forward recursion over the recorded frames.

\paragraph{Recorded frames.} The human data keeps the observation $s_t$ and corresponding action $a_t$ at every third simulator step and additional steps in which a task event was logged (a collision, a flag, or an obstacle close ahead). So, consecutive frames are one to three simulator steps apart. The trajectory $\zeta$ of Equation~\ref{eqn:likelihood-func} consists of the recorded frames $t = 1, \dots, T$ only ($T$ is the main text's $N$, since $N$ here is the observation's row count). Actions at unrecorded steps are unknown and are not scored. Given that the maximum possible lag is 3 frames ($\sim 100$ms), at most one subtask can end, and a new one begin, between two consecutive recorded frames. What happens between two frames is read from the two frames alone: goal (reach or miss) tests use the straight path between the ego's two recorded positions.

\paragraph{Persistent goals.} Once chosen, a subtask stays active until its goal is reached or missed. The goal is a fixed point on the road, so its label on the ego-relative goal grid moves toward the ego by the forward displacement between the two frames, rounded to whole $0.49$\,m bins. The goal ends between frames $t$ and $t+1$ if the straight path between the ego's two recorded positions passes within a goal's $1.0$\,m radius (reached, so a goal touched between frames counts), or if the ego has passed the goal's row (missed). In training and simulation, a subtask also ends after $H = 100$ steps, but at the ego's minimum speed of $15$\,m/s a goal is reached or passed long before that, so the likelihood leaves this rule out.

\paragraph{Object identities.} In training and simulation, \textsc{RemapByIdentity} identifies an object by its index in the simulator's object list. The recordings do not store that index (each recorded object carries only its type, position, velocity, size, and whether it can be crashed into or collected). So, for the likelihood function, we reconstruct identities from positions: each object in a slot at frame $t+1$ takes the identity of the nearest object (by absolute position) of the same type at frame $t$, one to one and at most $6$\,m away; otherwise it is treated as a new object. A mask bit moves with its object to whichever slot it occupies at $t+1$, a new object starts hidden, and for an object that moves out of view the $K$ slot drops out of the mask, so masks that differed only in that object's bit merge, and their probabilities add.

\paragraph{Low-level action distribution.} The recorded action is scored by the frozen SP's own categorical distribution over its 9 actions, the softmax of its actor output (Table~\ref{tab:SP-flow}), with no added noise or temperature:
\begin{equation}
\label{eq:PE-emission}
e_t(g, m) \;=\; \pi\big(a_t \mid \textsc{Augment}(\textsc{ApplyMask}(s_t, m),\, g,\, 0,\, a_{t-1},\, c_{\mathrm{env}})\big).
\end{equation}
The SP sees only the cars that $m$ shows, the goal $g$, the previous recorded action $a_{t-1}$ (idle before the first frame), $c_{\mathrm{env}} = 0.1$ as in SSP training, and a sub-episode step input held at $0$, since subtask age can not be tracked. %During SSP training the SP acted by its most probable action (Algorithm~\ref{alg:train-ssp}); the likelihood, and the simulations of fitted drivers, use its full distribution instead.

\paragraph{Forward recursion.} The recursion evaluates Equation~\ref{eqn:likelihood-func}. In the notation of this appendix, a subtask is $\tau = (g, m)$, $\mu_\theta(\tau \mid s_t) = \rho_t(g, m)$ from Equation~\ref{eq:HI-rho} ($\mathbf{w} = 0$ in the variants without heuristics), $\pi^*_\tau(a_t \mid s_t) = e_t(g, m)$, and the cognitive profile $\theta$ of the main text is the pair $(\theta, \mathbf{w})$. Let $\mathcal{E}_t$ be the goals that end between frames $t$ and $t+1$, so $\beta_\tau(s_{t+1})$ is $1$ if $g \in \mathcal{E}_t$ and $0$ otherwise, and let $\phi_t$ map a continuing subtask's label at $t$ to its label at $t+1$ (goal shift and mask relabeling). A continuing subtask stays the same and only its ego-relative representation changes, so $\one[\tau = \tau']$ pairs $(g', m')$ at $t$ with $\phi_t(g', m')$ at $t+1$.

Stopping the sum in Equation~\ref{eqn:likelihood-func} at frame $t$, with the subtask at that frame fixed to $\tau$, gives the partial sums

\begin{equation}
\label{eq:PE-alpha}
\alpha_t(\tau) \;=\; \sum_{\tau_{1:t-1}} \prod_{u=1}^{t} p_\theta(\tau_u \mid \tau_{u-1}, s_u)\, \pi^*_{\tau_u}(a_u \mid s_u), \qquad \tau_t = \tau,
\end{equation}

which represents the probability that the model, given the recorded states $s_1, \dots, s_t$, chooses exactly the recorded actions $a_1, \dots, a_t$. Moving each sum inside the product gives a recursive form:

\begin{equation}
\label{eq:PE-step}
\alpha_{t+1}(\tau') \;=\; \pi^*_{\tau'}(a_{t+1} \mid s_{t+1}) \sum_{\tau} p_\theta(\tau' \mid \tau, s_{t+1})\, \alpha_t(\tau).
\end{equation}

The null subtask $\tau_0$ always ends, so the first subtask is drawn from $\rho_1$:

\begin{equation}
\label{eq:PE-forward}
\begin{aligned}
\alpha_1(g, m) &= \rho_1(g, m)\, e_1(g, m), \\
\alpha_{t+1}(g, m) &= e_{t+1}(g, m) \Big[\, \rho_{t+1}(g, m) \sum_{g' \in \mathcal{E}_t} \sum_{m'} \alpha_t(g', m') \;+\; \sum_{(g', m') \in \phi_t^{-1}(g, m)} \alpha_t(g', m') \Big],
\end{aligned}
\end{equation}

where the first term pools the probability of every subtask whose goal ended between frames $t$ and $t+1$ (reached, missed) and passes it to $(g, m)$ with the probability $\rho_{t+1}(g, m)$ that $(g, m)$ is chosen next. The second term carries over the probability of the subtasks that continue; such a subtask stays the same and only its label changes. Usually exactly one label at $t$ maps to $(g, m)$ through $\phi_t(g, m)$. However, there can be more than one when a car loses its slot between the two frames, and two subtasks with the same goal whose masks differed only in whether that car was shown become identical at $t+1$: their probabilities add. Both terms are then weighted by the probability $e_{t+1}(g, m)$ of the recorded action. The likelihood of the episode under $(\theta, \mathbf{w})$ is then expressed as

\begin{equation}
\label{eq:PE-likelihood}
L(\theta, \mathbf{w}) \;=\; \sum_{(g, m)} \alpha_T(g, m).
\end{equation}

Computed this way, the likelihood needs a single pass through the frames, so the work grows in proportion to the length of the episode. Adding up the sum in Equation~\ref{eqn:likelihood-func} term by term would instead mean listing every possible sequence of subtasks, and the number of such sequences is multiplied by up to $6{,}144$ ($96\;\text{goals} \times 64\;\text{masks}$) with each additional frame. 

To avoid numerical underflow, $\alpha_t$ is computed in log space and renormalized at every frame; the normalizing constant at frame $t$ is then the probability of $a_t$ given the earlier recorded actions, so $\log L$ is the sum of the logarithms of the $T$ constants.

\paragraph{What is computed once.} $\theta$ and $\mathbf{w}$ enter only through $\rho_t$. The SP does not take $\theta$ as an input, so $e_t$, $\mathcal{E}_t$, $\phi_t$ and the heuristic values $f_j$ depend only on the recording and are computed once per episode. Each evaluation of $\log L$ then needs one batched SSP forward pass over all frames and goals, Equations~\ref{eq:HI-ubeh}--\ref{eq:HI-rho}, and the recursion, all differentiable, so automatic differentiation gives the exact gradient with respect to $\theta$ and $\mathbf{w}$.

% ---------------------------------------------------------------
% Fitting
% ---------------------------------------------------------------
\subsection{Maximizing the likelihood}\label{sec:app-PE_fit}

Three nested variants are fitted to each episode, in this order: the no-scopes model fits $\theta_{\mathrm{coll}}, \theta_{\mathrm{prox}}, \theta_{\mathrm{gflag}}$ with $\theta_{\mathrm{att}} = 0$ and $\mathbf{w} = 0$ (3 free coefficients; the SSP still chooses scopes, only the attention cost is zero); the no-heuristics model fits all four $\theta$ (4); and the fully parameterized model adds $w_{\mathrm{ttc}}, w_{\mathrm{path}}, w_{\min}$, and $w_{\mathrm{mean}}$ (8). Each $\theta$ entry is kept within its training range (Table~\ref{tab:SSP-dimensions}) and each weight within $[-\beta_j, \beta_j]$.

The likelihood is maximized by gradient ascent with the Adam optimizer. The coefficients' ranges differ widely, so each coefficient is rescaled to $[0, 1]$, and a step then moves every coefficient by about the same fraction of its range. After each step, a coefficient whose value falls out of the range $[0, 1]$ is set back to the nearest bound. The step size is $0.08$, with at most 60 steps, for the variants without heuristic weights. The variants with weights use $0.02$, with at most 200 steps, because a step of $0.08$ moves a weight by up to $0.08 \times 2\beta_j$ (for range $[-\beta_j, \beta_j]$), which overshoots.

A run stops when its best $\log L$ has improved by less than $0.01$ over 5 iterations and returns the best point it evaluated; a heuristic fit that never moves is rerun with the step size divided by 4, up to twice. The no-scopes fit starts at the center of its box. Every other variant starts from the solution of the variant it contains, with the added coefficients at $0$, so its $\log L$ is never below that variant's; the no-heuristics fit is also run from the center, keeping the better result.

% ---------------------------------------------------------------
% Estimates, comparison, simulation
% ---------------------------------------------------------------
\subsection{Estimates, model comparison and simulation}\label{sec:app-PE_post}

\paragraph{Intervals.} The uncertainty in $\theta$ is described on a small grid around the best fit. Along each free coefficient, the grid covers 3 standard deviations on either side of the best-fitting value, where the standard deviation comes from how sharply $\log L$ falls off around its maximum along that coefficient (treating the likelihood near its peak as Gaussian, the Laplace approximation). On each side this covers at least 5\% and at most 50\% of the coefficient's trained range, and it is cut off at the coefficient's bounds. The covered range is divided into three equal parts and the likelihood is evaluated at the middle of each, which gives 3 values per coefficient and $3^4 = 81$ grid points for four coefficients.

Under a uniform prior over the training ranges, each lattice point's posterior weight is proportional to its likelihood; $\theta$ is reported as the posterior mean, with the 5th and 95th percentiles as its interval. In the heuristic variants the lattice spans $\theta$ only, with the weights held at the maximum ($3^8 = 6{,}561$ points would be needed otherwise), so the $\theta$ intervals are conditional on the weights, and the weights are point estimates.

\paragraph{Simulating fitted drivers.} Whenever a subtask ends (reached or missed, as in SSP training), a new $(g, m)$ is drawn from $\rho_t$, the distribution the likelihood scores. The SP's actions are sampled from the same distribution the likelihood uses, it receives the actual sub-episode step count, and mask bits follow cars by \textsc{RemapByIdentity}.

\end{document}